\documentclass[letterpaper,journal]{IEEEtran}
\IEEEoverridecommandlockouts
\usepackage[T1]{fontenc}
\usepackage{latexsym}
\usepackage{setspace}
\usepackage{bm}
\usepackage{lipsum}
\usepackage{bbm}
\usepackage{algorithm}
\usepackage{algpseudocode}
\usepackage[hidelinks]{hyperref}
\usepackage{float}
\usepackage{tikz}
\usepackage{cancel}
\usetikzlibrary{arrows.meta,positioning,calc,decorations.pathreplacing,shapes.geometric,fit,backgrounds}

\algnewcommand\algorithmicforeach{\textbf{for each}}
\algdef{S}[FOR]{ForEach}[1]{\algorithmicforeach\ #1\ \algorithmicdo}

\usepackage{amsmath,graphicx,xcolor,mathcomSTEv4}
\usepackage{mathtools}

\usepackage[utf8]{inputenc}

\usepackage{amsmath}
\usepackage{amsfonts}
\usepackage{amssymb}
\usepackage{textcomp}
\usepackage{color}
\usepackage{xcolor}
\usepackage{amsthm}
\usepackage{bm}
\usepackage{mathrsfs}
\usepackage{graphicx}
\usepackage{subcaption}
\usepackage{epsf}
\usepackage{xpatch}
\usepackage{setspace} 
\usepackage{enumitem,kantlipsum}
\usepackage{multirow,booktabs}
\usepackage{latexsym}
\usepackage{accents}
\usepackage[export]{adjustbox}
\usepackage{dsfont}
\usepackage{mathcomSTEv4}
\usepackage{url}

\usepackage{tikz}
\usetikzlibrary{arrows,shapes,chains,matrix,positioning,scopes,patterns,calc,
decorations.markings,
decorations.pathmorphing,
}

\usepackage{pgfplots}
\pgfplotsset{compat=1.3}
\usepgflibrary{shapes}

\theoremstyle{definition}

\usepackage{amsfonts}
\usepackage{fancyhdr}
\usepackage{comment}
\usepackage{amsmath}
\usepackage{changepage}
\usepackage{stfloats}
\usepackage{amssymb}
\usepackage{graphicx}
\usepackage{color}
\usepackage{xcolor}
\usepackage{indentfirst}
\usepackage[font={small}]{caption}
\usepackage{tkz-graph}
\usetikzlibrary{graphs,graphs.standard}

\newtheorem{theorem}{Theorem}

\newtheorem{assump}[theorem]{Assumption}

\newtheorem{lemma}[theorem]{Lemma}

\newtheorem{proposition}[theorem]{Proposition}

\usepackage{mathtools}

\usepackage{accents}

\newcommand{\round}[1]{\operatorname{round}(#1)}

\usepackage[normalem]{ulem}
\definecolor{revieworange}{RGB}{210,100,0}
\newcommand{\reviewdel}[1]{{\color{black}\sout{#1}}}


\begin{document}
	\title{One-Shot Collaborative Learning via Generative Data Synthesis
	}
	
	\IEEEoverridecommandlockouts
	
	\author{William Weijia Zheng, 
		Hang Liu,~\IEEEmembership{Member,~IEEE}, and Ying-Jun~Angela~Zhang,~\IEEEmembership{Fellow,~IEEE}
		\thanks{W. W. Zheng and Y.-J. A. Zhang are with the Department of Information Engineering, The Chinese University of Hong Kong, Hong Kong SAR (emails: wjzheng@link.cuhk.edu.hk, yjzhang@ie.cuhk.edu.hk). H. Liu is with the State Key Laboratory of Internet of Things for Smart City and the Department of Electronic and Communication Engineering, University of Macau, Macao S.A.R. (email: hangliu@um.edu.mo).
		}
	}
	
	\maketitle

\begin{abstract}
Deep learning requires large volumes of training data, which are often distributively acquired across edge devices, IoT sensors, and other data-generating or collecting clients. To alleviate the substantial communication overhead associated with repeated data or model uploading, one-shot collaborative learning (CL) has emerged as a promising paradigm.  
Existing one-shot CL methods typically upload either locally trained models or local predictors for server-side aggregation, which may suffer from insufficient representation of local data or high sensitivity to data heterogeneity. 
In this work, we argue that representations of local data distributions can provide sufficient information for the server to synthesize training samples and perform downstream learning. Motivated by this, we propose a communication-efficient one-shot CL approach in which each client uploads a locally trained parametric generator, and the server selectively synthesizes a training dataset for downstream centralized training. 
We show that the downstream learning performance is governed by the Wasserstein distance between the true and synthetic data distributions, and we develop a data-mixing algorithm to optimize the mixing proportions of samples synthesized by individual generators by minimizing the feature-domain Fr\'echet Distance (FD), which serves as a tractable surrogate for distribution matching. 
Experiments on real-world image-classification datasets demonstrate that the proposed approach outperforms existing baselines
, particularly under heterogeneous data distributions.
	\end{abstract}

	\section{Introduction}
	\label{sec:intro}
	
	Modern machine learning increasingly relies on data generated by multiple owners, including mobile devices, hospitals, vehicles, and edge sensors. In the ideal centralized-learning paradigm, all data are collected by a server and a model is trained on the pooled dataset. This approach is statistically attractive because the model trainer has direct access to the empirical global distribution. In practice, however, raw-data centralization is often infeasible due to communication cost, privacy regulations, data-ownership constraints, and institutional policies \cite{9084352}
    . \emph{Collaborative learning} (CL), also known as distributed learning, addresses this tension by enabling multiple data owners to jointly train or construct a model without directly pooling their raw data. A prominent paradigm under CL is \emph{federated learning} (FL)~\cite{fedavg17}, where clients keep data local and communicate locally computed model updates to a server. In this sense, FL replaces data sharing with model sharing and has become a representative solution for privacy-sensitive and bandwidth-limited collaborative training.
	
	Despite this advantage, FL inherits a fundamental communication burden. In standard algorithms such as Federated Averaging (FedAvg)~\cite{fedavg17}, clients repeatedly download the global model, perform local training, and upload updated parameters or gradients to the server. This \emph{iterative} exchange may last for thousands of rounds before reaching satisfactory accuracy. A large body of work therefore seeks to improve communication efficiency within the iterative model-aggregation framework. Representative techniques include gradient quantization~\cite{qsgd}, sparsification \cite{UnbiasedSparsification,Wang2023AdaptiveSparsification}, infrequent synchronization~\cite{localSGD}, client scheduling~\cite{ClientScheduling,Chen2021JointLearningCommunications}, asynchronous aggregation~\cite{AsyncFL,Wang2022AsyncWireless}, and over-the-air computation~\cite{FL_ota_2020,shi2021ota-dfl}. These methods reduce the per-round payload, synchronization frequency, or wireless-access overhead, and have substantially improved the practicality of FL systems.
	
	Nevertheless, improving each communication round does not change the underlying information flow: every client repeatedly converts its local data into model updates, and the server repeatedly aggregates these updates to approximate the behavior of centralized training. This mechanism is intrinsically challenged by data heterogeneity. Because each local update is computed from a client-specific distribution, it is not merely a noisy version of the global update; it can drift toward the local objective and deviate from the global descent direction~\cite{FedAvgNonIID,SCAFFOLD}. Correcting this drift typically requires repeated interaction between the clients and server. Consequently, communication remains tied to the optimization horizon: standard convergence guarantees are still expressed in terms of the number of communication rounds $T$, e.g., $\mathcal{O}(1/T)$-type rates in convex settings and $\mathcal{O}(1/\sqrt{T})$ stationarity rates in non-convex settings~\cite{localSGD,FedAvgNonIID}. Thus, many communication-efficient FL techniques reduce the constant factor of communication, but still rely on iterative exchange to gradually correct the bias induced by local data distributions.
	
	An alternative direction is to abandon iterative aggregation and study \emph{one-shot collaborative learning}, where each client communicates only once and the server constructs the final model without further client interaction.\footnote{In the context of FL, this setting is often referred to as one-shot federated learning.} This setting is attractive for collaborations with strict governance requirements, limited communication opportunities, or deployments in which repeated synchronization is costly or undesirable. The central question then becomes what information should be delivered in this single communication round.
	
	Existing one-shot CL methods can be organized according to the object communicated from clients to the server; see Table~\ref{tab:paradigm_compare}. A first line communicates \emph{model parameters} and performs one-round model fusion, ranging from directly combining local models' results~\cite{guha2019_OFL} to clustering clients with similar distributions~\cite{dennis2021heterogeneity} or aligning neurons through optimal transport before fusion~\cite{OTFusion}. Such methods are simple, but parameter fusion is fragile under non-IID data because neural networks are not uniquely parameterized and independently trained models may encode incompatible representations. A second line communicates \emph{local predictors} and trains a student model by knowledge distillation. Some methods require public data to align local models~\cite{FedKT}, while data-free approaches such as \textsc{DENSE}~\cite{DENSE} synthesize inputs from uploaded classifiers. However, the server still observes the data only through logits or decision boundaries, which may not preserve the diversity and class balance of heterogeneous local datasets. A third line communicates complete local models and deploys them as \emph{an ensemble or mixture of experts}, as in \textsc{IntactOFL}~\cite{IntactOFL} and FedOV~\cite{FedOV}. This avoids destructive parameter averaging, but the deployed model size and inference cost scale with the number of clients. Across these methods, the communicated object is a task-specific model artifact, including parameters, predictions, or predictors, rather than a direct representation of the local training distributions.
	
	This observation exposes a mismatch at the core of one-shot CL. The data owners possess samples from local data distributions, while the model trainer needs enough information about the \emph{global} data distribution to train a high-performing model. Parameters, logits, and complete predictors are only indirect, task-dependent, and deficient surrogates for local data. 
    They describe what a local model became after training, not the distribution from which a global model should be learned. This motivates a more basic question: \emph{what should each client communicate\reviewdel{, at minimum,} to represent the characteristics of its local training data for global learning?} Instead of asking only how to compress model updates more aggressively, we ask \emph{whether the client can communicate a reusable representation of its local data distribution}.
	
	A natural answer is suggested by generalization theory. The performance of a trained model is governed not only by the number of training samples, but also by how well the training distribution matches the target data-generating distribution; see, e.g., \cite{ShalevShwartz2014,MAL-112} and the references therein. When a model is trained on synthetic data, its excess risk depends on the distributional gap between the synthetic and real data distributions~\cite{UnderstandingGDA}. This observation shifts the focus from matching model parameters to matching data distributions. In parallel, modern generative models have made substantial progress in learning and sampling from complex distributions \cite{Croitoru2023DiffusionSurvey}. Variational autoencoders (VAEs) learn latent-variable generative models through variational inference and amortized encoder-decoder training~\cite{VAE2014}; generative adversarial networks (GANs)~\cite{GAN_2014} provide an adversarial approach to distribution learning, diffusion models~\cite{DDPM,DiffusionBeatGAN,SongEtAl2021} achieve high-quality generation through iterative denoising, and latent diffusion models~\cite{LatentDiffusion} improve scalability by generating in a compressed latent space. Theoretical studies also provide finite-sample insights into how well generative models can approximate target distributions~\cite{HowWellGANs,Ji2021GANTheory}. These developments suggest that a trained generator can serve as a compact, reusable, and sample-producing representation of a client's local data distribution. 
	
	Generative models have already been widely used for data augmentation, synthetic data generation, and privacy-preserving data release~\cite{Gui2023GANSurvey,Xu2019GANobfuscator,dpdm}. As their modeling quality and training/sampling toolchains improve \cite{DPM1, DPM2}, local generative-model training becomes an increasingly plausible option for distributed clients with sufficient computational resources. In CL, the role of generative models can be more fundamental. 
    IFL-GAN uses maximum mean discrepancy to weight locally trained generator updates during federated training~\cite{Li2023IFLGAN}. We treat a locally trained generator as the \emph{communicated object} itself, and we believe this communication should be one-shot. 

    FedCVAE~\cite{FedCVAE} communicates locally trained conditional-VAE decoders and local label distributions for server-side data synthesis. FedDiff~\cite{FedDiff} uploads class-conditioned diffusion models once to generate server-side training data. While FedDiff studies learning under differential privacy (DP), our focus is a systematic quality-aware control of the client-class mixture through FD optimization, with risk analysis motivating distribution matching and offline and online algorithms controlling synthesis. 
    %
    Under this information flow, the client no longer sends a local solution to be fused, distilled, or used in an ensemble; it sends an interface through which the server can query an approximation of the client's learned distribution. After one upload, the server can repeatedly synthesize (class-conditional) samples, evaluate the usefulness of different client-class generation units, and aggregate synthetic data without accessing raw records or requiring clients to remain online. Under this viewpoint, the server is therefore no longer forced to aggregate partially biased local predictors; instead, it can reconstruct a synthetic approximation of the global data distribution and train a compact model centrally.

	\begin{table*}[t]
		\centering
		\caption{Comparison of CL methods. Here, $K$ denotes the number of clients, and $T$ denotes the number of communication rounds.}
		\label{tab:paradigm_compare}
		\vspace{-1pt}
		\renewcommand{\arraystretch}{1.1}
		\setlength{\tabcolsep}{3.5pt}
		\resizebox{0.97\textwidth}{!}{
			\begin{tabular}{@{}lcccccccc@{}}
				\toprule
				Approach & Raw data & Communicated & Communication & Deployment & Need public & Architecture & {Quality-aware} & Related \\
				& remain local? & object & rounds & size & data? & agnostic? & {mixture optimization} & work\\
				\midrule
				Centralized Learning & \texttimes & Data & $1$ & $\mathcal{O}(1)$ & \texttimes & \checkmark & {---} & \\
				FL & \checkmark & Model updates & $\mathcal{O}(T)$ & $\mathcal{O}(1)$ & \texttimes & \texttimes & {---} & \cite{fedavg17,SCAFFOLD} \\
				\midrule
				\multicolumn{9}{@{}l}{\textit{One-shot CL:}} \\
				\;\;One-shot aggregation & \checkmark & Models & $1$ & $\mathcal{O}(1)$ & \texttimes & \texttimes & --- & \cite{guha2019_OFL,dennis2021heterogeneity,OTFusion} \\
				\;\;Knowledge distillation & \checkmark & Classifiers & $1$ & $\mathcal{O}(1)$ & \checkmark/\texttimes & \checkmark & {---} & \cite{FedKT,DENSE} \\
				\;\;Mixture of Experts & \checkmark & Models & $1$ & $\mathcal{O}(K)$ & \texttimes & --- & --- & \cite{IntactOFL,FedOV} \\
                \;\;Generator-based synthesis & \checkmark & Generators & $1$ & $\mathcal{O}(1)$ & \texttimes &  \checkmark &  \texttimes & \cite{FedCVAE,FedDiff} \\
				\;\;\textbf{Proposed approach} & \checkmark & \textbf{Generators} & $\mathbf{1}$ & $\mathcal{O}(1)$ & \textbf{\texttimes} & \textbf{\checkmark} & \checkmark & This work\\
				\bottomrule
		\end{tabular}}
	\end{table*}
	
	\subsection{Our Contributions}
	Motivated by this perspective, we develop a quality-aware one-shot CL method based on client-side \emph{local generative modeling} and server-side \emph{selective synthesis}. Each client independently trains a local generative model on its private dataset and uploads the trained generator to the server in one communication round \cite{zheng2026oneshot}. The server then synthesizes a global training dataset from the uploaded generators and trains a compact downstream model centrally on the synthetic data. This design preserves the main benefit of CL (raw data remain local) while avoiding iterative model aggregation. 
    Clients may use generative architectures suited to their data modalities and computational budgets, while the server trains a single deployable model for the target task.
	
	The main technical challenge is that \emph{not} all local generators or generation units should contribute \emph{equally} to the synthetic training set. A generator trained on a large and representative dataset may produce faithful samples, whereas a generator trained on scarce, skewed, or noisy data may distort the global distribution. Therefore, drawing synthetic samples merely in proportion to local dataset sizes is generally insufficient. The server must determine how much to sample from each generation unit without directly observing the underlying local data, and it must do so efficiently: exhaustive pre-sampling from every generation unit can be wasteful when many clients or classes are present and some generation units are ultimately assigned small weights.
	
	We address these challenges by formulating selective synthesis as a distribution-matching problem. Specifically, the server chooses a mixing proportion over all generation units by minimizing the \emph{Fr\'echet Distance} (FD)~\cite{FIDpaper} between empirical real-data moments and synthetic-mixture moments in a fixed feature space. 
    %
    FD compares Gaussian distributions fitted to the first two feature moments~\cite{DowsonLandau1982}, providing a tractable surrogate for distribution matching. 
    We first present an offline algorithm that solves the resulting synthetic-data mixing problem to global optimality when sufficiently accurate per generation unit feature statistics are already available. Furthermore, to avoid an expensive initial sampling phase, we develop an online sampling algorithm that interleaves sample generation, feature-statistics estimation, and FD minimization.
	
	The problem studied in this paper is therefore the following: given a set of local generative models trained independently by distributed clients, how can the server synthesize a global training dataset in one communication round so that the final model approaches the performance of centralized learning? Our answer is to \emph{communicate local distributional representations through generators, optimize their synthetic-data mixture by FD minimization, and train the global model on the resulting synthetic dataset}. The main contributions are summarized as follows:
	
	\begin{itemize}[leftmargin=*]
		\item 
        \textbf{Quality-aware one-shot CL via local distributional representations.}
        We develop a systematic method for quality-aware selective synthesis within a generative-model-based one-shot CL framework in which clients upload local generators and compact feature summaries.
        %
        The uploaded generators provide reusable representations of distributed private datasets, from which the server selectively synthesizes a global training set for downstream learning.

        This design reduces communication by avoiding iterative client-server transmission, which is especially valuable when repeated synchronization is costly or difficult to schedule. It also provides architectural flexibility: clients may independently choose generative models suited to their data modalities and local computational capabilities.

		\item \textbf{Generalization analysis for downstream learning under data synthesis.}
		We establish a population-risk bound for general Lipschitz downstream training losses, showing that the training optimality gap between the synthetic-data model and the ideal centralized-data model is controlled by the Wasserstein distance between the true and synthetic distributions. This result provides 
        a theoretical motivation for using FD as a tractable surrogate for distributional quality for the server-side synthetic training set, and motivates the proposed quality-aware formulation of the synthetic-data mixing problem.
		
		\item \textbf{Selective synthesis algorithms for FD-guided data mixing.}
		We develop two algorithms that trade off statistical optimality and computational complexity. Given sufficiently accurate feature statistics for each client-class generation unit, we show that the offline FD-minimization problem is convex and can be solved to global optimality via numerical methods. To reduce the computational cost of drawing high-dimensional samples from multiple generation units, we further propose a scalable online synthesis algorithm that adaptively estimates local feature statistics while dynamically controlling the synthetic-data sampling process. We establish that the online algorithm preserves asymptotic optimality while reducing the need for exhaustive preliminary sampling.

	\end{itemize}
	
	Numerical results indicate that the proposed method surpasses one-shot baselines and maintains stability, with even more advantages under severe data heterogeneity. 
	
	\subsection{Organization and Notation}
	\label{subsec:intro_org}
	
	The remainder of this paper is organized as follows. Section~\ref{sec:method} presents the system model and motivates distributional representations. Section~\ref{sec:framework} introduces the proposed one-shot CL framework and the system design formulation. Section~\ref{sec:offline_synthesis} 
    presents the selective data synthesis methods. Section~\ref{sec:joint_analysis} provides a comprehensive analysis of the proposed methods. Section~\ref{sec:simulation} reports numerical results, and Section~\ref{sec:conclusions} concludes the paper.
	
	Unless otherwise specified, 
    %
    %
    bold uppercase letters denote probability distributions, and calligraphic letters denote sets. For a set $\mathcal{A}$, $|\mathcal{A}|$ denotes its cardinality. We use $\|x\|$ and $\|x\|_2$ interchangeably for the Euclidean norm and $\|A\|_F$ for the Frobenius norm. The symbols $\mathbf I$ and $\mathbf 1$ denote the identity matrix and all-ones vector of appropriate dimensions. 
For a supervised learning task, $\mathsf{X}\subset\mathbb{R}^d$, $\mathsf{Y}$, and $\mathsf{Z}=\mathsf{X}\times\mathsf{Y}$ denote the input space, label space, and joint data space, respectively. A data sample is $z=(x,y)\in\mathsf{Z}$.
We write $\mathsf{X}\to\mathsf{Y}$ for the set of all measurable functions from $\mathsf{X}$ to $\mathsf{Y}$. A supervised model with parameter $\theta$ is denoted by $h_\theta\in(\mathsf{X}\to\mathsf{Y})$, and maps an input $x\in\mathsf{X}$ to a prediction in $\mathsf{Y}$. A loss function is denoted by $\ell:(\mathsf{X}\to\mathsf{Y})\times\mathsf{Z}\to\mathbb{R}$ and measures the discrepancy between $h_\theta(x)$ and the true label $y$. The population risk with respect to (w.r.t.) a data distribution $\mathbf{D}$ is
\[
R_{\mathbf{D}}(h_\theta)
\triangleq
\mathbb{E}_{z\sim\mathbf{D}}[\ell(h_\theta,z)].
\]
For a finite dataset $\mathcal{S}$, the empirical risk is
\[
\widehat R_{\mathcal{S}}(h_\theta)
\triangleq
\frac{1}{|\mathcal{S}|}\sum_{z\in\mathcal{S}}\ell(h_\theta,z).
\]
The population-risk minimizer under $\mathbf{D}$ is denoted by $\theta^\star(\mathbf{D})$, whereas the empirical-risk minimizer over $\mathcal{S}$ is denoted by $\hat\theta(\mathcal{S})$. When the argument is clear, we abbreviate $R_{\mathbf{D}}(h_{\theta^\star(\mathbf{D})})$ and $\widehat R_{\mathcal{S}}(h_{\hat\theta(\mathcal{S})})$ as $R_{\mathbf{D}}(\theta^\star)$ and $\widehat R_{\mathcal{S}}(\hat\theta)$, respectively.

\section{System Model}
\label{sec:method}

\subsection{CL Framework}
\label{subsec:learning_objective}

Consider a CL system with $K$ clients coordinated by a server. 
Each client $k$ holds a private labeled dataset
$\mathcal{S}_k=\{z_i=(x_i,y_i)\}_{i=1}^{|\mathcal{S}_k|}$, where each sample is drawn i.i.d.\ from a client-specific distribution $\mathbf{D}_k$ over the data space $\mathsf{Z}=\mathsf{X}\times\mathsf{Y}$.
Let $\mathcal{S}=\cup_{k=1}^K\mathcal{S}_k$ denote the global dataset that would be available under centralized learning. The corresponding data distribution of $\mathcal{S}$ is the mixture
\begin{equation}
	\mathbf{D}\triangleq \sum_{k=1}^K \alpha_k \mathbf{D}_k,\qquad
	\alpha_k=\frac{|\mathcal{S}_k|}{|\mathcal{S}|}.
	\label{eq:revised_global_distribution}
\end{equation}
The learning objective is to find a model parameter $\theta$ that minimizes the population risk\footnote{In a practical setup, even for centralized training the server observes only a finite training set $\mathcal{S}$ rather than the population distribution $\mathbf{D}$. The empirical risk $\widehat R_{\mathcal{S}}(h_\theta)$ is therefore usually used as a finite-sample approximation of $R_{\mathbf{D}}(h_\theta)$.}
\begin{equation}
	\theta^\star(\mathbf{D}) \in
	\arg\min_{\theta\in\Theta} R_{\mathbf{D}}(h_\theta)
	\triangleq
	\arg\min_{\theta\in\Theta}
	\mathbb{E}_{z\sim\mathbf{D}}[\ell(h_\theta,z)].
	\label{eq:revised_centralized_objective}
\end{equation}

Centralized learning solves \eqref{eq:revised_centralized_objective} by directly uploading $\mathcal{S}$ to the server, which is often infeasible due to privacy, ownership, and communication constraints. Iterative FL avoids raw-data sharing, but it repeatedly exchanges model updates between the clients and the server. In contrast, this work considers a one-shot CL setting: each client communicates with the server only \emph{once}, after which the server must construct the final model without further client interaction.

Under this one-shot constraint, the key design question is what each client should upload. Let $\Gamma_k$ denote the uploaded representation produced by client $k$ from $\mathcal{S}_k$. This representation should satisfy three requirements. First, it should preserve the information from $\mathcal{S}_k$ that is relevant to optimizing \eqref{eq:revised_centralized_objective}. Second, it should be reusable by the server after the client goes offline. Third, it should enable the server to construct training samples or training objectives without directly observing the raw dataset $\mathcal{S}_k$. The following subsection explains why a distributional representation is suitable for this purpose.

\subsection{Motivation for Distributional Representations}
\label{subsec:distributional_sufficiency}

The model in \eqref{eq:revised_centralized_objective} is defined by the target distribution $\mathbf{D}$. Therefore, if the server can train on samples drawn from a distribution $\mathbf{Q}$ sufficiently close to $\mathbf{D}$, the resulting model should approach the ideal centralized model. The next result makes this intuition explicit through a probably approximately correct (PAC)-style bound that combines a distribution-mismatch term and a finite-sample generalization term.

\begin{lemma}[PAC-style risk transfer via Wasserstein distance]
	\label{lem:pac_wasserstein}
	Let $\mathbf D,\mathbf{Q}$ be two distributions with finite second $\rho$-moment. Let $\widetilde{\mathcal{S}}=\{\widetilde z_i\}_{i=1}^M$ contain $M$ i.i.d.\ samples from $\mathbf{Q}$. Suppose the following minimizers exist:
	\[
	\hat\theta(\widetilde{\mathcal{S}})
	\in \arg\min_{\theta\in\Theta}\widehat R_{\widetilde{\mathcal{S}}}(h_\theta),
	\qquad
	\theta^\star(\mathbf{Q})
	\in \arg\min_{\theta\in\Theta}R_{\mathbf{Q}}(h_\theta)
	\]
	where $\hat\theta(\widetilde{\mathcal{S}})$ is the empirical-risk minimizer over the synthetic training set, and $\theta^\star(\mathbf{Q})$ is the population-risk minimizer under $\mathbf{Q}$.
	Let $\rho$ be a metric on $\mathsf{Z}$. Suppose that, for every $\theta\in\Theta$, the function $z\mapsto \ell(h_\theta,z)$ is $L$-Lipschitz w.r.t. the ground distance $\rho$, i.e.,
	$\forall z,z'\in\mathsf{Z},
	|\ell(h_\theta,z)-\ell(h_\theta,z')|
	\leq L\rho(z,z')
	$. 
	The same $\rho$ is used as the ground metric in the Wasserstein distance below. Suppose also that with probability at least $1-\delta$ over $\widetilde{\mathcal{S}}$,
	\begin{equation}
		\sup_{\theta\in\Theta}
		\left|
		R_{\mathbf{Q}}(h_\theta)
		-
		\widehat R_{\widetilde{\mathcal{S}}}(h_\theta)
		\right|
		\leq \epsilon_M(\delta),
		\label{eq:revised_uniform_convergence}
	\end{equation}
	where $\epsilon_M(\delta)$ is a uniform-convergence term that bounds the worst-case gap between empirical and population risks, and typically decreases as the number of synthetic samples $M$ increases. Then, with probability at least $1-\delta$,
	\begin{align}
		R_{\mathbf{D}}(h_{\hat\theta(\widetilde{\mathcal{S}})})
		-
		R_{\mathbf{D}}(h_{\theta^\star(\mathbf{D})})
		\notag& \leq
		2L W_1(\mathbf{D},\mathbf{Q})+2\epsilon_M(\delta)
		\notag\\
		&\leq
		2L W_2(\mathbf{D},\mathbf{Q})+2\epsilon_M(\delta),
		\label{eq:revised_pac_wasserstein_bound}
	\end{align}
	where $W_p(\cdot,\cdot)$ denotes the $p$-Wasserstein distance defined as
	\[
	W_p(\mathbf{D},\mathbf{Q})
	\triangleq
	\left(
	\inf_{\pi\in\Pi(\mathbf{D},\mathbf{Q})}
	\int_{\mathsf{Z}\times\mathsf{Z}}
	\rho(z,z')^p\,d\pi(z,z')
	\right)^{1/p},
	\]
	and $\Pi(\mathbf{D},\mathbf{Q})$ is the set of couplings with marginals $\mathbf{D}$ and $\mathbf{Q}$.
\end{lemma}

\begin{IEEEproof}
	Abbreviate $h_{\hat\theta}=h_{\hat\theta(\widetilde{\mathcal{S}})}$, $h_{\mathbf{Q}}=h_{\theta^\star(\mathbf{Q})}$, and $h_{\mathbf{D}}=h_{\theta^\star(\mathbf{D})}$. We decompose the left-hand side of \eqref{eq:revised_pac_wasserstein_bound} as
	\begin{align*}
		&R_{\mathbf{D}}(h_{\hat\theta})-R_{\mathbf{D}}(h_{\mathbf{D}})\\
		=&\underbrace{R_{\mathbf{D}}(h_{\hat\theta})-R_{\mathbf{Q}}(h_{\hat\theta})}_{T_1}
		+\underbrace{R_{\mathbf{Q}}(h_{\hat\theta})-\widehat R_{\widetilde{\mathcal{S}}}(h_{\hat\theta})}_{T_2}\\
		&+\underbrace{\widehat R_{\widetilde{\mathcal{S}}}(h_{\hat\theta})
			-\widehat R_{\widetilde{\mathcal{S}}}(h_{\mathbf{Q}})}_{T_3}
		+\underbrace{\widehat R_{\widetilde{\mathcal{S}}}(h_{\mathbf{Q}})
			-R_{\mathbf{Q}}(h_{\mathbf{Q}})}_{T_4}\\
		&+\underbrace{R_{\mathbf{Q}}(h_{\mathbf{Q}})-R_{\mathbf{Q}}(h_{\mathbf{D}})}_{T_5}
		+\underbrace{R_{\mathbf{Q}}(h_{\mathbf{D}})-R_{\mathbf{D}}(h_{\mathbf{D}})}_{T_6}.
	\end{align*}
	By the definition of $\hat\theta(\widetilde{\mathcal{S}})$ and $\theta^\star(\mathbf{Q})$, we have $T_3\leq 0$ and $T_5\leq 0$. The uniform-convergence bound in \eqref{eq:revised_uniform_convergence} gives $T_2\leq \epsilon_M(\delta)$ and $T_4\leq \epsilon_M(\delta)$. It remains to bound $T_1$ and $T_6$. For any fixed $h_\theta$, the Kantorovich--Rubinstein duality, e.g., \cite[Lemma 1]{2018OT_GenBnds}, gives
	$
	|R_{\mathbf{D}}(h_\theta)-R_{\mathbf{Q}}(h_\theta)|
	\leq L W_1(\mathbf{D},\mathbf{Q}).
	$
	Applying this bound to $T_1$ and $T_6$ yields $T_1+T_6\leq 2L W_1(\mathbf{D},\mathbf{Q}),$
	which proves the first inequality in \eqref{eq:revised_pac_wasserstein_bound}. The second inequality in \eqref{eq:revised_pac_wasserstein_bound} follows from the monotonicity of Wasserstein distances, namely $W_1(\mathbf{D},\mathbf{Q})\leq W_2(\mathbf{D},\mathbf{Q})$.
\end{IEEEproof}

Lemma~\ref{lem:pac_wasserstein} shows that, after controlling the finite-sample term $\epsilon_M(\delta)$, matching the synthetic distribution  $\mathbf Q$ to $\mathbf D$ controls the excess-risk term. This motivates the proposed one-shot CL approach: each client should upload  a reusable representation of local distribution, from which the server should synthesize samples from a distribution that is close to $\mathbf{D}$. 


\section{Proposed One-Shot CL Approach}
\label{sec:framework}
\subsection{One-Shot CL via Local Generative Modeling}
\label{subsec:generative_framework}
\begin{figure*}[t]
	\centering
	\includegraphics[scale=0.42]{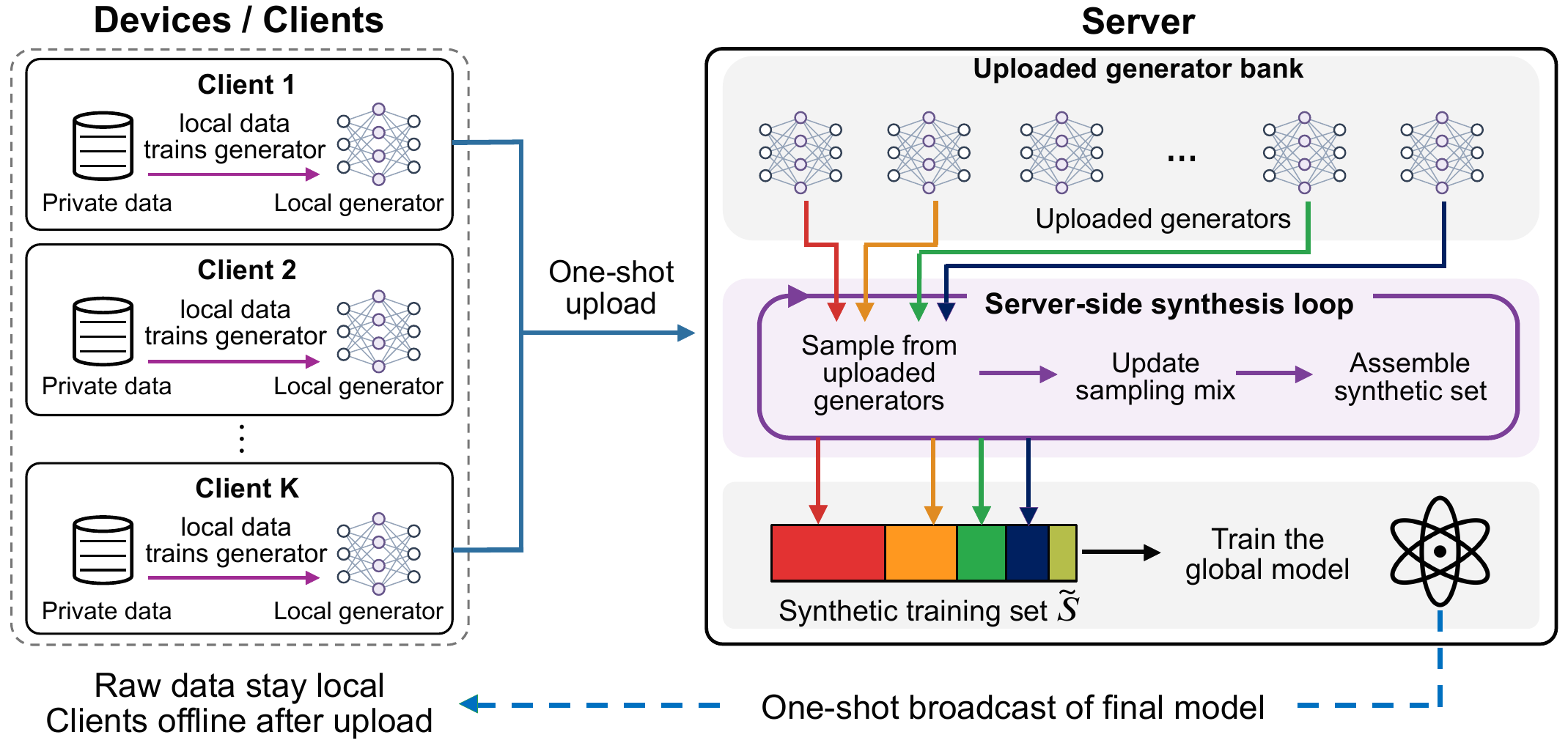}
	\caption{Operational information flow in the proposed one-shot CL framework. Each client keeps its private data local, trains a local generator, and uploads the generator and feature summaries once. The server repeatedly samples from the uploaded generator bank, updates the sampling mixture, assembles a synthetic training set, trains one global model, and broadcasts it once; clients need not remain online after their upload.}
	\label{fig:framework}
\end{figure*}

Motivated by Lemma~\ref{lem:pac_wasserstein}, client $k$ uploads a generative model
$\Gamma_k$ trained on $\mathcal S_k$. Its induced
distribution $\mathbf P_k$ is intended to approximate
$\mathbf D_k$. Once uploaded, $\Gamma_k$ supports repeated
server-side sampling while raw data remain local and clients
need not participate further.
Clients may use heterogeneous generative models suited to their
data modalities and computational budgets, such as diffusion
models or simpler Gaussian mixture models. The framework is
therefore architecture-agnostic.


As illustrated in Fig.~\ref{fig:framework}, clients upload their generators once; the server synthesizes $\widetilde{\mathcal S}$, trains the global
model, and broadcasts it to the clients. More independently drawn
samples ordinarily reduce $\epsilon_M(\delta)$ in Lemma~\ref{lem:pac_wasserstein} but
increase generation, storage, and training costs, motivating a
total synthetic-data budget $M$.

For class-conditional supervised learning, it is useful to distinguish not only clients but also client-class generation sources. We define the set of generation units as
\begin{equation}
	\mathcal{U}\triangleq
	\{(k,c): \text{client } k \text{ holds samples of class } c\},
	\label{eq:revised_unit_set}
\end{equation}
where each unit corresponds to one client-class pair. For a unit $u=(k,c)$, let $\mathbf{P}_u\equiv\mathbf{P}_{k,c}$ denote the distribution induced by drawing samples from $\Gamma_k$ conditioned on class $c$. The server assigns a mixing proportion
\[
\beta=[\beta_{k,c}]_{(k,c)\in\mathcal{U}}
\in \Delta^{|\mathcal{U}|-1},
\]
where we use $\beta_u$ or $\beta_{k,c}$ interchangeably to denote the fraction of synthetic samples drawn from unit $u$, and
\[
\Delta^{|\mathcal{U}|-1} \coloneqq \bigl\{ v \in \mathbb{R}^{|\mathcal{U}|}: \mathbf{1}^\top v=1,\; v_u \geq 0,\;\forall u \in \mathcal{U} \bigr\}
\]
is the probability simplex over all generation units. The induced synthetic distribution is therefore
\begin{align}
	\mathbf{P}(\beta)
	=
	\sum_{u\in\mathcal{U}}\beta_u\mathbf{P}_u.
	\label{eq:revised_synthetic_distribution}
\end{align}

Given a total synthetic-data budget $M$, the server constructs $\widetilde{\mathcal{S}}$ by drawing $\beta_u M$ samples from each unit $u$, with integer counts rounded to sum to $M$, and then solves
\begin{equation}
	\hat\theta(\widetilde{\mathcal{S}}) \in
	\arg\min_{\theta\in\Theta}
	\widehat R_{\widetilde{\mathcal{S}}}(h_\theta).
	\label{eq:revised_global_training}
\end{equation}

\subsection{FD Minimization for Generation-Quality-Aware Mixing}
\label{subsec:fd_objective}
\label{sec:fd_objective}

Sampling in proportion to local dataset sizes is reasonable when
generator fidelity is comparable. However, fidelity also depends
on data quality, model architecture, and computational and
training budgets. Lemma~\ref{lem:pac_wasserstein} therefore motivates choosing $\beta$
by distributional quality, through the Wasserstein distance
between the true and synthetic distributions:
\begin{align}
\beta \in \arg\min_{\beta\in\Delta^{|\mathcal{U}|-1} } W_2(\mathbf D,\mathbf P(\beta)).\label{eq_minbeta}
\end{align}

Two challenges arise in solving \eqref{eq_minbeta}. First, the server has access to neither the raw dataset $\mathcal S$ nor the true distribution $\mathbf D$. The optimization therefore requires a criterion that the clients and server can evaluate consistently without exchanging raw data. Second, even if $\mathbf D$ were known, evaluating the $W_2$ distance between high-dimensional distributions would be costly, let alone searching for a minimizing $\beta$. These challenges motivate a tractable formulation that exploits distributional structure. In particular, the squared $W_2$ distance between two multivariate Gaussian distributions has a closed-form expression in terms of their means and covariances, known as the FD~\cite{DowsonLandau1982}. This expression makes \eqref{eq_minbeta} tractable for Gaussian data or data that admit a multivariate Gaussian approximation. General input data, such as natural images and time series, are highly structured and multimodal, and are typically not Gaussian. We therefore consider a feature extractor that maps the raw inputs to a feature space in which a Gaussian approximation is more appropriate.

Specifically, we consider a predefined deterministic feature extractor $f:\mathsf Z\to\mathbb R^m$. The mapping $f$ is $L_f$-Lipschitz, fixed, and shared by all clients and the server before one-shot CL begins. For example, InceptionV3 is widely used to extract lower-dimensional features from high-resolution images~\cite{FIDpaper,inceptionv3}. A standard approach to evaluate image-generation quality is to compute the squared $W_2$ distance between Gaussian distributions fitted to real and generated image features. With InceptionV3 features, this metric is known as the Fr\'echet Inception Distance (FID). For video data, the Inflated 3D ConvNet (I3D) model \cite{I3D} is widely used for feature extraction instead of InceptionV3.

For distributions $\mathbf D$ and $\mathbf P(\beta)$ in the original data space, let $f_\#\mathbf D$ and $f_\#\mathbf P(\beta)$ denote the push-forwards under $f$. In particular, if $z\sim\mathbf D$, then $f(z)\sim f_\#\mathbf D$. Since $f$ is $L_f$-Lipschitz, contraction property of Wasserstein distance gives
$$W_2\!\left(\mathbf D,\mathbf P(\beta)\right)\geq W_2\!\left(f_\#\mathbf D,f_\#\mathbf P(\beta)\right)/L_f.$$
Furthermore, the Gelbrich bound~\cite{Gelbrich1990} states that the $W_2$ distance between two distributions is bounded below by the distance between Gaussian distributions with the corresponding means and covariances. Let $\mathcal G(\mathbf A)$ denote the Gaussian distribution with the same mean and covariance as a probability distribution $\mathbf A$. Then $W_2\!\left(f_\#\mathbf D,f_\#\mathbf P(\beta)\right)\geq W_2\!\left(\mathcal G(f_\#\mathbf D),\mathcal G(f_\#\mathbf P(\beta))\right)$. To evaluate the Gaussian $W_2$ distance, we define the feature means and regularized covariances of the true data and each generation unit as
\begin{align}
&\mu_{\mathbf D}=\mathbb E_{Z\sim\mathbf D}[f(Z)],\qquad \Sigma_{\mathbf D}=\operatorname{Cov}_{Z\sim\mathbf D}[f(Z)]+\lambda I;\notag\\
&\mu_u \triangleq \mu_{\mathbf P_u}= \mathbb E_{Z_u\sim\mathbf P_u}[f(Z_u)], \notag \\  
& \Sigma_u \triangleq \Sigma_{\mathbf P_u} =\operatorname{Cov}_{Z_u\sim\mathbf P_u}[f(Z_u)]+\lambda I. 
\label{sigma_eq}
\end{align}
Here, a small constant $\lambda>0$ regularizes the covariances to ensure positive definiteness and improve numerical stability. The true-data feature mean and regularized covariance are $\mu_{\mathbf D}$ and $\Sigma_{\mathbf D}$, respectively. The corresponding quantities for the synthetic mixture $f_\#\mathbf P(\beta)$ are
\begin{align}
\mu_\beta(\phi) &=\sum_{u\in\mathcal U}\beta_u\mu_u, \label{eq:population_synthetic_mean}\\
\Sigma_\beta(\phi) &=-\mu_\beta(\phi)\mu_\beta(\phi)^\top +\sum_{u\in\mathcal U}\beta_u (\Sigma_u+\mu_u\mu_u^\top), \label{eq:population_synthetic_cov}
\end{align}
where $\phi=\{(\mu_u,\Sigma_u):u\in\mathcal U\}$ collects the per-unit feature means and regularized covariances. Combining the preceding relations gives
\begin{align}
&L_f^2 W_2^2\!\left(\mathbf D,\mathbf P(\beta)\right)\geq W_2^2\!\left( \mathcal G(f_\#\mathbf D),\mathcal G(f_\#\mathbf P(\beta))\right)  \notag\\
&=\underbrace{\begin{aligned}[t]
&\|\mu_{\mathbf D}-\mu_\beta(\phi)\|_2^2\\
&+\operatorname{tr}\!\left(\Sigma_{\mathbf D}+\Sigma_\beta(\phi)-2\bigl(\Sigma_{\mathbf D}^{\frac{1}{2}}\Sigma_\beta(\phi) \Sigma_{\mathbf D}^{\frac{1}{2}}\bigr)^{\frac{1}{2}}\right).
\end{aligned}}_{\triangleq g(\beta;\mu_{\mathbf D},\Sigma_{\mathbf D},\phi)} \label{eq:fd_definition}
\end{align}
The right-hand side $g(\cdot)$ is the FD objective under the feature mapping $f$. 
This moment-based surrogate provides a tractable objective for systematic quality-aware mixture optimization.
The covariance regularization in \eqref{sigma_eq} stabilizes the matrix square root when empirical covariances are rank deficient, which is a standard trick in computing FD. 

Motivated by \eqref{eq:fd_definition}, we select $\beta$ by minimizing the feature-space FD $g(\beta;\mu_{\mathbf D},\Sigma_{\mathbf D},\phi)$ in place of the $W_2$ distance in the original data space:
\begin{align}
\beta^\star_{\text{pop}} \in \arg\min_{\beta\in\Delta^{|\mathcal{U}|-1} } g(\beta;\mu_{\mathbf D},\Sigma_{\mathbf D},\phi).\label{eq_minbeta2}
\end{align}

\section{Selective Data Synthesis At the Server}
\label{sec:offline_synthesis}

To solve \eqref{eq_minbeta2}, the server needs both the real-data feature moments $(\mu_{\mathbf D},\Sigma_{\mathbf D})$ and the per-unit synthetic-data feature moments $\phi=\{(\mu_u,\Sigma_u):u\in\mathcal U\}$. The real-data moments must be estimated, in a distributed manner, at the clients without exposing raw data, whereas the synthetic-data moments can be estimated at the server by sampling from the uploaded generators. 
%


\subsection{Distributed Estimation of Real-Data Feature Statistics}
\label{subsec:distributed_real_statistics}

Each client $k$ computes its local feature mean and empirical covariance using its local dataset $\mathcal{S}_k$ and the shared feature extractor $f$ as
\begin{align}
\widehat\mu_{\mathbf D_k} &=\frac{1}{|\mathcal S_k|}\sum_{z\in\mathcal S_k}f(z),\notag\\
\widehat\Sigma_{\mathbf D_k} &=\frac{1}{|\mathcal S_k|}\sum_{z\in\mathcal S_k} (f(z)-\widehat\mu_{\mathbf D_k})(f(z)-\widehat\mu_{\mathbf D_k})^\top+\lambda I. \label{eq:local_real_stats_offline}
\end{align}
Then, each client $k$ uploads these statistics and its sample count, $(|\mathcal S_k|,\widehat\mu_{\mathbf D_k},\widehat\Sigma_{\mathbf D_k})$, together with the generator $\Gamma_k$ in the same communication round. Uploading these summaries incurs negligible overhead compared with $\Gamma_k$.

Using the weights $\alpha_k$ defined in \eqref{eq:revised_global_distribution}, the server reconstructs the mean of the pooled empirical feature distribution as
\begin{equation}
\widehat\mu_{\mathbf D}=\sum_{k=1}^K\alpha_k\widehat\mu_{\mathbf D_k} \label{eq:global_real_mean_offline}
\end{equation}
and its regularized covariance as
\begin{align}
\widehat\Sigma_{\mathbf D} ={}&\sum_{k=1}^K\alpha_k\left[\widehat\Sigma_{\mathbf D_k}+(\widehat\mu_{\mathbf D_k}-\widehat\mu_{\mathbf D})(\widehat\mu_{\mathbf D_k}-\widehat\mu_{\mathbf D})^\top\right]\notag\\
={}&\sum_{k=1}^K\alpha_k(\widehat\Sigma_{\mathbf D_k}+\widehat\mu_{\mathbf D_k}\widehat\mu_{\mathbf D_k}^\top)-\widehat\mu_{\mathbf D}\widehat\mu_{\mathbf D}^\top.\label{eq:global_real_cov_offline}
\end{align}

\subsection{Offline Synthetic-Data Statistics Estimation}
\label{subsec:offline_synthetic_statistics}

The server uses the received generators $\{\Gamma_k\}_k$ to estimate the per-unit feature statistics $\mu_u$ and $\Sigma_u$ defined in \eqref{sigma_eq}. For the offline procedure, we assume that the server has already drawn sufficiently many samples from each generation unit $u=(k,c)\in\mathcal{U}$ to estimate these statistics. Specifically, each unit provides a synthetic dataset $\widetilde{\mathcal{S}}_u^{\mathrm{off}}$ containing $N_{\mathrm{off}}\gg 1$ samples.
The empirical feature mean and regularized covariance of unit $u$ are given by
\begin{align}
\widehat{\mu}_u &= \frac{1}{|\widetilde{\mathcal{S}}_u^{\mathrm{off}}|} \sum_{z'\in\widetilde{\mathcal{S}}_u^{\mathrm{off}}} f(z'), \notag\\
\widehat{\Sigma}_u &= \frac{1}{|\widetilde{\mathcal{S}}_u^{\mathrm{off}}|} \sum_{z'\in\widetilde{\mathcal{S}}_u^{\mathrm{off}}} (f(z')-\widehat{\mu}_u)(f(z')-\widehat{\mu}_u)^\top+\lambda I. \label{eq:synthetic_unit_stats_offline}
\end{align}
Let $\widehat{\phi}^{\mathrm{off}}\triangleq\{(\widehat{\mu}_u,\widehat{\Sigma}_u): u\in\mathcal{U}\}$ collect these per-unit estimates. For any candidate mixing proportion $\beta\in\Delta^{|\mathcal{U}|-1}$, the estimated mean of the synthetic feature mixture is
\begin{equation}
\widehat{\mu}_{\beta} = \sum_{u\in\mathcal{U}}\beta_u\widehat{\mu}_u. \label{eq:synthetic_mean_offline}
\end{equation}
The corresponding regularized covariance estimate is
\begin{align}
\widehat{\Sigma}_{\beta} &= -\widehat{\mu}_\beta\widehat{\mu}_\beta^\top + \sum_{u\in\mathcal{U}} \beta_u \left( \widehat{\Sigma}_u+\widehat{\mu}_u\widehat{\mu}_u^\top \right). \label{eq:synthetic_cov_offline}
\end{align}

\subsection{Offline FD Optimization Algorithm}
\label{offlinesec}
Substituting the estimated real-data and synthetic-data feature statistics into \eqref{eq_minbeta2} yields the offline data-mixing problem:
\begin{equation}
\widehat{\beta}^{\mathrm{off}} \in \arg\min_{\beta\in\Delta^{|\mathcal{U}|-1}} g(\beta;\widehat\mu_{\mathbf D},\widehat\Sigma_{\mathbf D}, \widehat\phi^{\mathrm{off}}). \label{eq:offline_fd_problem}
\end{equation}
The following proposition establishes the convexity of the FD objective w.r.t. the mixing proportion.
\begin{proposition}
	\label{prop:offline_fd_convexity}
	The FD value $g(\beta;\cdot)$ in \eqref{eq:fd_definition} is convex in $\beta$ over $\Delta^{|\mathcal U|-1}$.
\end{proposition}

The proof is given in Section~\ref{subsec:offline_convexity_proof}. Since $g(\beta;\cdot)$ is convex in $\beta$ and the feasible set is a simplex, \eqref{eq:offline_fd_problem} can be solved using a standard convex optimization solver.

Algorithm~\ref{alg:offline_synthesis_algo} summarizes the resulting data synthesis procedure. The parameter $N_{\mathrm{off}}$ specifies the initial number of samples drawn per generation unit, and $\round{M\widehat\beta_u^{\mathrm{off}}}$ denotes the number of samples allocated to unit $u$. For each unit, the server selects samples uniformly without replacement from the available pool and generates additional samples only if the pool is insufficient to meet this allocation.

Accurate estimation of the synthetic-data feature statistics in \eqref{eq:synthetic_unit_stats_offline} requires a large number of samples from each generation unit. Generating these samples can be computationally expensive, particularly for overparameterized generative models such as diffusion models~\cite{DDPM,SongEtAl2021}. Moreover, some samples used for statistics estimation may be excluded from the final synthetic training set during sample selection in Algorithm~\ref{alg:offline_synthesis_algo}. This potential waste motivates the online selective synthesis algorithm in the next subsection, which avoids requiring a large initial sample pool for every generation unit.

\begin{algorithm}[t]
	\caption{Offline selective data synthesis for one-shot CL.}
	\label{alg:offline_synthesis_algo}
	
	\algrenewcommand\algorithmicrequire{\textbf{Input:}}
	\algrenewcommand\algorithmicensure{\textbf{Output:}}
	
	\begin{algorithmic}[1]
		\Require Generators $\{\Gamma_k\}$; $\widehat\mu_{\mathbf D},\widehat\Sigma_{\mathbf D}$; $N_{\mathrm{off}}$, $M$, and $\lambda$.
		\Ensure Synthetic training set $\widetilde{\mathcal{S}}$ and trained model $\hat\theta(\widetilde{\mathcal{S}})$.
		\ForEach{unit $u=(k,c)\in\mathcal{U}$} \text{in parallel}
		\State Independently draw $N_{\mathrm{off}}$ samples from $\Gamma_k$ conditioned on class $c$ and store them in $\widetilde{\mathcal S}_u^{\mathrm{off}}$
		\State Compute $(\widehat{\mu}_u,\widehat{\Sigma}_u)$ using \eqref{eq:synthetic_unit_stats_offline}
		\EndFor
		\State $\widehat{\beta}^{\mathrm{off}}\gets \arg\min_{\beta\in\Delta^{|\mathcal{U}|-1}} g(\beta;\widehat\mu_{\mathbf D},\widehat\Sigma_{\mathbf D},\widehat\phi^{\mathrm{off}})$
		\ForEach{unit $u=(k,c)\in\mathcal{U}$}
		\State $s(u)\gets\min\{\round{M\widehat\beta^\mathrm{off}_{u} },N_{\mathrm{off}}\}$
		\State Select $s(u)$ samples uniformly without replacement from $\widetilde{\mathcal S}_u^{\mathrm{off}}$ to form $\widetilde{\mathcal S}_u$
		\If{$\round{M\widehat\beta^\mathrm{off}_{u}}>s(u)$}
		\State Independently draw $\round{M\widehat\beta^\mathrm{off}_{u}}-s(u)$ additional samples from $\Gamma_k$ conditioned on class $c$ and add them to $\widetilde{\mathcal S}_u$
		\EndIf
		\EndFor
		\State $\widetilde{\mathcal{S}}\gets \bigcup_{u\in\mathcal{U}}\widetilde{\mathcal{S}}_u$
		\State Train $\hat\theta(\widetilde{\mathcal{S}})$ on $\widetilde{\mathcal{S}}$ according to \eqref{eq:revised_global_training}
	\end{algorithmic}
\end{algorithm}

\subsection{Online Selective Synthesis Algorithm}
\label{sec:online_synthesis}

To avoid generating a large initial sample pool for every generation unit, we propose an online selective synthesis algorithm that draws synthetic samples sequentially and refines the feature-statistics estimates as sampling proceeds. This approach is particularly relevant when sample generation is computationally expensive, as with diffusion models and large foundation models.

Algorithm~\ref{alg:online_sampling_algo} summarizes the procedure. Before the first iteration, the server draws $B_0\ll N_{\mathrm{off}}$ samples from each generation unit to obtain initial feature-statistics estimates. Let $\widetilde{\mathcal S}_{u}^{(r)}$ denote the accumulated synthetic dataset for unit $u$ at the beginning of iteration $r=1,2,\ldots$, with $\widetilde{\mathcal S}_{u}^{(1)}$ containing the initial $B_0$ samples. The running feature-moment estimates $\widehat{\phi}^{(r)}=\{(\widehat\mu_{u}^{(r)},\widehat\Sigma_{u}^{(r)}):u\in\mathcal U\}$ are computed as
\begin{align}
\widehat\mu_{u}^{(r)} &= \frac{1}{|\widetilde{\mathcal S}_{u}^{(r)}|} \sum_{z\in\widetilde{\mathcal{S}}_{u}^{(r)}} f(z), \notag\\
\widehat\Sigma_{u}^{(r)} &= \frac{1}{|\widetilde{\mathcal S}_{u}^{(r)}|} \sum_{z\in\widetilde{\mathcal{S}}_{u}^{(r)}} (f(z)-\widehat\mu_{u}^{(r)})(f(z)-\widehat\mu_{u}^{(r)})^\top+\lambda I. \label{eq:synthetic_unit_stats}
\end{align}
Then the server updates the mixing proportion by solving
\begin{equation}
\widehat{\beta}^{(r)} \in \arg\min_{\beta\in\Delta^{|\mathcal{U}|-1}} g(\beta;\widehat\mu_{\mathbf D},\widehat\Sigma_{\mathbf D},\widehat\phi^{(r)}). \label{eq:online_fd_problem}
\end{equation}

At iteration $r$, the server generates $B_r=\min\{B,M-\sum_{u\in\mathcal U}|\widetilde{\mathcal S}_{u}^{(r)}|\}$ new samples with $B$ denoting the maximum number of new samples. After adding these samples to the corresponding pools, the server identifies the units with the smallest pools, selects one uniformly at random, and draws one additional sample from that unit. This additional sample ensures that units with small mixing weights continue to receive samples for statistics estimation. The updated pools form $\{\widetilde{\mathcal S}_{u}^{(r+1)}\}_{u\in\mathcal U}$. Sampling continues until the aggregated synthetic dataset contains $M$ samples. For positive integers $B_0$ and $B$ with $B_0|\mathcal U|\leq M$, the procedure requires at most $\lceil \frac{M-B_0|\mathcal U|}{B} \rceil $ iterations.
%

We show in Section \ref{subsec:conditional_convergence} that the expected FD-objective gap of the online mixture relative to the benchmark based on exact, noiseless generator-unit moments vanishes as the number of iterations increases. Meanwhile, note that repeatedly solving \eqref{eq:online_fd_problem} introduces additional optimization cost, but avoiding unused samples can reduce the sampling cost. The online method is therefore advantageous when the savings in sample generation and feature extraction outweigh the cost of the additional FD optimizations. Section~\ref{subsec:complexity_analysis} provides the detailed complexity comparison.

\begin{algorithm}[t]
\caption{Online selective data synthesis for one-shot CL.}
\label{alg:online_sampling_algo}
\algrenewcommand\algorithmicrequire{\textbf{Input:}}
\algrenewcommand\algorithmicensure{\textbf{Output:}}
\begin{algorithmic}[1]
\Require Generators $\{\Gamma_k\}$; $\widehat\mu_{\mathbf D},\widehat\Sigma_{\mathbf D}$; $M$, $B$, $B_0$ and $\lambda$.
\Ensure Synthetic training set $\widetilde{\mathcal S}$ and trained model $\hat\theta(\widetilde{\mathcal S})$.
\ForEach{unit $u=(k,c)\in\mathcal U$} \text{in parallel}
\State Independently draw $B_0$ samples from $\Gamma_k$ conditioned on class $c$ and store them in $\widetilde{\mathcal S}_{u}^{(1)}$
\EndFor
\State Initialize $r\gets 1$
\While{$\sum_{u\in\mathcal U}|\widetilde{\mathcal S}^{(r)}_{u}|<M$}
\State Compute $\widehat\phi^{(r)}=\{(\widehat\mu_{u}^{(r)},\widehat\Sigma_{u}^{(r)}):u\in\mathcal U\}$ using \eqref{eq:synthetic_unit_stats}
\State $\widehat\beta^{(r)}\gets\arg\min_{\beta\in\Delta^{|\mathcal U|-1}}g(\beta;\widehat\mu_{\mathbf D},\widehat\Sigma_{\mathbf D},\widehat\phi^{(r)})$
\State $B_r\gets\min\{B,M-\sum_{u\in\mathcal U}|\widetilde{\mathcal S}_{u}^{(r)}|\}$
\State Allocate $B_r-1$ samples according to $\widehat\beta^{(r)}$, with counts $\round{(B_r-1)\widehat\beta^{(r)}_{u}}$ for $\forall u$
\ForEach{unit $u=(k,c)\in\mathcal U$}
\State Initialize $\widetilde{\mathcal S}_{u}^{(r+1)}\gets \widetilde{\mathcal S}_{u}^{(r)}$
\State Independently draw $\round{(B_r-1)\widehat\beta_{u}^{(r)}}$ samples from $\Gamma_k$ conditioned on class $c$ and add them to $\widetilde{\mathcal S}_{u}^{(r+1)}$
\EndFor
\State $\mathcal U'\gets\operatorname*{arg\,min}_{u\in\mathcal U}|\widetilde{\mathcal S}_{u}^{(r+1)}|$
\State Select a unit $u'=(k',c')$ uniformly from $\mathcal U'$
\State Independently draw one sample from $\Gamma_{k'}$ conditioned on class $c'$ and add it to $\widetilde{\mathcal S}_{u'}^{(r+1)}$
\State $r\gets r+1$
\EndWhile
\State $\widetilde{\mathcal S}\gets\bigcup_{u\in\mathcal U}\widetilde{\mathcal S}_{u}^{(r)}$
\State Train $\hat\theta(\widetilde{\mathcal S})$ on $\widetilde{\mathcal S}$ according to \eqref{eq:revised_global_training}
\end{algorithmic}
\end{algorithm}

\subsection{Proof of Proposition~\ref{prop:offline_fd_convexity}}
\label{subsec:offline_convexity_proof}
Let $\mathbb{S}_+^m$ denote the cone of $m\times m$ positive semidefinite matrices. 
Two lemmas follow.

\begin{lemma}
	\label{lem:offline_covariance_concavity}
	The map $\beta\mapsto\widehat{\Sigma}_\beta$ defined in \eqref{eq:synthetic_cov_offline} is operator concave on $\Delta^{|\mathcal{U}|-1}$, i.e.,
$
\widehat{\Sigma}_{(1-\tau)\beta+\tau\beta'} \succeq (1-\tau)\widehat{\Sigma}_{\beta} +\tau\widehat{\Sigma}_{\beta'} 
$
for all $\beta,\beta'\in\Delta^{|\mathcal{U}|-1}$ and $\tau\in[0,1]$.
\end{lemma}

\begin{IEEEproof}
	Define $A_u\triangleq \widehat{\Sigma}_u+\widehat{\mu}_u\widehat{\mu}_u^\top,$ and $m(\beta)\triangleq\sum_{u\in\mathcal{U}}\beta_u\widehat{\mu}_u.
    $
	Then $\widehat{\Sigma}_\beta=\sum_u\beta_u A_u-m(\beta)m(\beta)^\top$. Let $\bar{\beta}=(1-\tau)\beta+\tau\beta'$. The affine term satisfies
\[
\sum_u\bar{\beta}_u A_u = (1-\tau)\sum_u\beta_u A_u +\tau\sum_u\beta'_u A_u.
\]
	Thus, it remains to compare the mean-correction terms. Since $m(\bar{\beta})=(1-\tau)m(\beta)+\tau m(\beta')$, we have
\begin{align*}
&\widehat{\Sigma}_{\bar{\beta}} - ((1-\tau)\widehat{\Sigma}_{\beta} +\tau\widehat{\Sigma}_{\beta'} )\\
 = & \tau(1-\tau) \left(m(\beta)-m(\beta')\right) \left(m(\beta)-m(\beta')\right)^\top \succeq 0.
\end{align*}
	This proves the desired result. 
\end{IEEEproof}

\begin{lemma}
	\label{lem:offline_square_root_concavity}
	For fixed $S\succeq 0$, the map
\[
\Psi(M) \triangleq \mathrm{tr}\!\left( (S^{1/2}MS^{1/2})^{1/2} \right), \qquad M\in\mathbb{S}_+^m,
\]
	is concave and monotone nondecreasing with respect to the Loewner order.
\end{lemma}

\begin{IEEEproof}
	The map $M\mapsto S^{1/2}MS^{1/2}$ is linear on $\mathbb{S}_+^m$. The matrix square-root map $X\mapsto X^{1/2}$ is operator monotone and operator concave on $\mathbb{S}_+^m$ by the L\"owner-Heinz theorem~\cite[Theorem 2.6]{LownerHeinzRef}. Therefore, $M\mapsto(S^{1/2}MS^{1/2})^{1/2}$ is monotone and operator concave. Taking the trace preserves both properties, which proves the claim.
\end{IEEEproof}

\begin{IEEEproof}[Proof of Proposition~\ref{prop:offline_fd_convexity}]
	Let
$
A_u=\widehat{\Sigma}_u+\widehat{\mu}_u\widehat{\mu}_u^\top.
$
Let the fixed target moments be $(\mu,\Sigma)$ and set $S=\Sigma$. Using \eqref{eq:synthetic_mean_offline} and \eqref{eq:synthetic_cov_offline}, the part of $g(\beta;\mu,\Sigma,\widehat\phi^{\mathrm{off}})$ excluding the matrix-square-root term can be written as
\begin{align*}
&\|\mu-\widehat{\mu}_\beta\|_2^2 +\mathrm{tr}(S) +\mathrm{tr}(\widehat{\Sigma}_\beta)\\
= & \|\mu\|_2^2+\mathrm{tr}(S) -2\mu^\top  \textstyle\sum_u\beta_u\widehat{\mu}_u +\textstyle\sum_u\beta_u\mathrm{tr}(A_u),
\end{align*}
	which is affine in $\beta$. Hence, convexity is determined by the remaining $-2\Psi(\widehat{\Sigma}_\beta)$, where $ \Psi(M)= \mathrm{tr}\!\left( (S^{1/2}MS^{1/2})^{1/2} \right).$
    
	By Lemma~\ref{lem:offline_covariance_concavity}, $\widehat{\Sigma}_\beta$ is operator concave in $\beta$. By Lemma~\ref{lem:offline_square_root_concavity}, $\Psi$ is concave and monotone nondecreasing. Therefore, for any $\tau\in[0,1]$ and $\bar{\beta}=(1-\tau)\beta+\tau\beta'$,
\begin{align*}
\Psi(\widehat{\Sigma}_{\bar{\beta}}) &\geq \Psi\!\left( (1-\tau)(\widehat{\Sigma}_\beta) +\tau(\widehat{\Sigma}_{\beta'}) \right)\\
& \geq (1-\tau)\Psi(\widehat{\Sigma}_\beta) +\tau\Psi(\widehat{\Sigma}_{\beta'}).
\end{align*}
	Thus, $\Psi(\widehat{\Sigma}_\beta)$ is concave in $\beta$, and its negative is convex. Adding the affine terms above completes the proof.
\end{IEEEproof}

\section{Performance Analysis}
\label{sec:joint_analysis}

This section analyzes the common FD objective used by the offline and online methods. The uploaded generators and the empirical real-data target are fixed before server-side sampling. The remaining statistical error comes from estimating the moments of each generator unit, either from the offline per-unit pools or from the running online pools.

\subsection{Assumptions and Useful Bounds}

\begin{assump}[Bounded features]
	\label{assump:bounded_feature}
	$\exists$ constant $C_0>0$ such that $\|f(z)\|_2\leq C_0$ almost surely for $\forall z\sim \mathbf{D}_k$ and $\forall z\sim\mathbf P_u$. 
\end{assump}

Assumption~\ref{assump:bounded_feature} bounds the feature moments needed to analyze the FD objective. The following lemmas establish its sensitivity to moment-estimation errors and bound the errors in the estimated means and covariances.

\begin{lemma}[Lipschitz continuity of the regularized FD objective]
\label{lem:lipschitz_fid}
For two collections of unit moments, define
$$
\delta({\phi},\widehat{\phi} )= \max_{u\in\mathcal U} \bigl(\|\mu_u-\widehat{\mu}_u\|_2+\|\Sigma_u-\widehat{\Sigma}_u\|_F\bigr).
$$
For population and estimated moment collections under Assumption~\ref{assump:bounded_feature} --- namely ${\phi}=\{(\mu_{u},\Sigma_{u}):u\in\mathcal U\}$ as defined in \eqref{sigma_eq}, and its estimate $\widehat{\phi}=\{ (\widehat{\mu}_u,\widehat{\Sigma}_u) : u\in\mathcal U\}$ --- with the common fixed regularizer $\lambda>0$, there is a finite constant $L_\lambda$ depending only on $(C_0,m,\lambda)$ such that, for every $\beta\in\Delta^{|\mathcal U|-1}$,
\begin{align*}
&|g(\beta;\widehat\mu_{\mathbf D},\widehat\Sigma_{\mathbf D},{\phi})-g(\beta;\widehat\mu_{\mathbf D},\widehat\Sigma_{\mathbf D}, \widehat{\phi})| \leq L_\lambda  \delta({\phi}, \widehat{\phi} ) .
\end{align*}
That is, $g(\beta;\widehat\mu_{\mathbf D},\widehat\Sigma_{\mathbf D}, \phi )$ is Lipschitz continuous in $\phi$, when all other parameters are fixed.
\end{lemma}
\begin{IEEEproof}
Fix $\beta\in\Delta^{|\mathcal U|-1}$ and set
$\varepsilon=\delta(\phi,\widehat\phi)$.
Let $(\mu_\beta,\Sigma_\beta)$ and
$(\widehat\mu_\beta,\widehat\Sigma_\beta)$ denote the corresponding
mixture moments. By Assumption~\ref{assump:bounded_feature},
all unit, mixture, and target means have norm at most $C_0$.
Since $\beta$ lies in the simplex,
\[
\|\mu_\beta-\widehat\mu_\beta\|_2
\le \textstyle \sum_u\beta_u\|\mu_u-\widehat\mu_u\|_2
\le \varepsilon.
\]
Applying
$\|aa^\top-bb^\top\|_F
\le(\|a\|_2+\|b\|_2)\|a-b\|_2$
to the unit and mixture outer products in the covariance formula gives
\[
\begin{aligned}
\|\Sigma_\beta-\widehat\Sigma_\beta\|_F
&\le \varepsilon+2C_0 (\varepsilon +\|\mu_\beta-\widehat\mu_\beta\|_2) \le (1+4C_0)\varepsilon.
\end{aligned}
\]

To control the matrix-square-root term, define
\[
A=S^{1/2}\Sigma_\beta S^{1/2},
\qquad
B=S^{1/2}\widehat\Sigma_\beta S^{1/2}, 
\]
with $S=\widehat\Sigma_{\mathbf D}$. The common ridge regularization gives
$S,\Sigma_\beta,\widehat\Sigma_\beta\succeq\lambda I$,
so $A,B\succeq\lambda^2 I$.
Also, bounded features imply $\|S\|_2\le C_0^2+\lambda$.
Thus, the Frobenius-norm bound for matrix square roots yields
\[
\begin{aligned}
\|A^{\frac{1}{2}}-B^{\frac{1}{2}}\|_F
&\le \frac{1}{2\lambda}\|A-B\|_F \le \frac{C_0^2+\lambda}{2\lambda}
      \|\Sigma_\beta-\widehat\Sigma_\beta\|_F.
\end{aligned}
\]
Finally, the squared-mean term changes by at most
$4C_0\|\mu_\beta-\widehat\mu_\beta\|_2$.
Combining this estimate with
$|\operatorname{tr}(H)|\le\sqrt m\,\|H\|_F$
in \eqref{eq:fd_definition}, we obtain
\[
\begin{aligned}
&|g(\beta;\widehat\mu_{\mathbf D},S,\phi)
  -g(\beta;\widehat\mu_{\mathbf D},S,\widehat\phi)|\\
&\quad\le
4C_0\|\mu_\beta-\widehat\mu_\beta\|_2
+\sqrt m\,\|\Sigma_\beta-\widehat\Sigma_\beta\|_F\\
&\qquad\quad
+2\sqrt m\,\|A^{1/2}-B^{1/2}\|_F\\
&\quad\le
\left[
4C_0+\sqrt m(1+4C_0)
\left(2+\frac{C_0^2}{\lambda}\right)
\right]\varepsilon.
\end{aligned}
\]
Taking the bracketed coefficient as $L_\lambda$ proves the claim.
\end{IEEEproof}

\begin{lemma}[Joint mean and covariance estimation]
	\label{lem:moment_error}
For any generation unit $u\in\mathcal U$, let
$X_i=f(Z_{u,i})$, $i=1,\ldots,n$, be i.i.d. feature samples
with mean $\mu_u$ and regularized covariance $\Sigma_u$,
where $Z_{u,i}\sim\mathbf P_u$ and $n\ge1$.
Let $\widehat\mu_{u,n}$ and $\widehat\Sigma_{u,n}$ denote
their sample mean and regularized sample covariance,
respectively. 
Under Assumption~\ref{assump:bounded_feature},
\begin{align}
\mathbb E\|\widehat\mu_{u,n}-\mu_u\|_2 &=\mathcal O(n^{-1/2}),\notag\\
\mathbb E\|\widehat\Sigma_{u,n}-\Sigma_u\|_F &=\mathcal O(n^{-1/2}). \label{eq:fixed_moment_error}
\end{align}
\end{lemma}

\begin{IEEEproof}
	Let $Y_i=X_i-\mu_u$ and $\overline Y=n^{-1}\sum_iY_i$. Independence gives $\mathbb E\|\overline Y\|_2^2=\operatorname{tr}(\Sigma_u-\lambda I)/n\leq C_0^2/n$, so Cauchy--Schwarz yields the mean-estimation bound. For the covariance estimate,
$
\widehat\Sigma_{u,n}-\lambda I=\frac{1}{n}\sum_{i=1}^nY_iY_i^\top-\overline Y\overline Y^\top.
$
Bounded features imply that the expected Frobenius-norm error of $n^{-1}\sum_iY_iY_i^\top$ is $\mathcal O(n^{-1/2})$, while $\mathbb E\|\overline Y\overline Y^\top\|_F=\mathbb E\|\overline Y\|_2^2=\mathcal O(n^{-1})$. The common $\lambda I$ term cancels, so the covariance-estimation bound follows.
\end{IEEEproof}

At the start of online iteration $r$, the least-sampled exploration rule ensures
\[
B_0+\left\lfloor\frac{r-1}{|\mathcal U|}\right\rfloor \leq n_u^{(r)} \leq B_0+(r-1)B.
\]
Here, $n_u^{(r)} \triangleq |\widetilde{\mathcal S}_{u}^{(r)} |$. Thus, for fixed $|\mathcal U|$ and $B$, Lemma~\ref{lem:moment_error} gives an $\mathcal O(r^{-1/2})$ rate for both online moment-estimation errors.

\subsection{Asymptotic Optimality of the Selective Synthesis Algorithms}
\label{subsec:conditional_convergence}

Unless otherwise specified, expectations in this section are taken over server-side sampling conditional on the fixed uploaded generators and empirical target moments. Define a benchmark minimizer using the exact generator-unit moments: 
\[
\beta^\star \in \arg\min_{\beta\in\Delta^{|\mathcal U|-1}}g(\beta;\widehat\mu_{\mathbf D},\widehat\Sigma_{\mathbf D},\phi).
\]

\begin{theorem}[Offline and online FD-objective gaps]
	\label{thm:online_sample_convergence}
	Under Assumption~\ref{assump:bounded_feature}, for a fixed finite set of generation units $\mathcal U$ and fixed online batch size $B$, if the displayed FD subproblems are solved exactly, then
\small
\begin{align}
\mathbb E\!\left[ g(\widehat\beta^{\mathrm{off}};\widehat\mu_{\mathbf D},\widehat\Sigma_{\mathbf D},\phi) -g(\beta^\star;\widehat\mu_{\mathbf D},\widehat\Sigma_{\mathbf D},\phi)\right] &=\mathcal O(N_{\mathrm{off}}^{-1/2}), \label{eq:offline_conditional_gap}\\
\mathbb E\!\left[ g(\widehat\beta^{(r)};\widehat\mu_{\mathbf D},\widehat\Sigma_{\mathbf D},\phi ) -g(\beta^\star;\widehat\mu_{\mathbf D},\widehat\Sigma_{\mathbf D},\phi )\right] &=\mathcal O(r^{-1/2}). \label{eq:online_conditional_gap}
\end{align}
	The constants depend on $(|\mathcal U|,B,C_0,m,\lambda)$. 
    
\end{theorem}

\begin{IEEEproof}
Let $\widehat\phi$ denote either $\widehat\phi^{\mathrm{off}}$ or $\widehat\phi^{(r)}$, and let $\widehat\beta$ minimize $g(\beta;\widehat\mu_{\mathbf D},\widehat\Sigma_{\mathbf D},\widehat\phi)$. We abbreviate $g(\beta;\phi) \coloneqq g(\beta;\widehat\mu_{\mathbf D},\widehat\Sigma_{\mathbf D}, \phi)$ here, to simplify notation, as $(\widehat\mu_{\mathbf D},\widehat\Sigma_{\mathbf D})$ is fixed. By the optimality of $\widehat\beta$ for the estimated objective and of $\beta^\star$ for the benchmark objective,
\begin{align*}
0\leq & g(\widehat\beta; \phi)-g(\beta^\star; \phi)\\
=& g(\widehat\beta; \phi) -g(\widehat\beta; \widehat\phi)+g(\widehat\beta; \widehat\phi) -g(\beta^\star; \phi)  \\
\overset{(\clubsuit)}{\leq} & g(\widehat\beta; \phi) -g(\widehat\beta; \widehat\phi)+g(\beta^\star; \widehat\phi) -g(\beta^\star; \phi) \\
\leq & 2\sup_{\beta\in\Delta^{|\mathcal U|-1}} |g(\beta;\widehat\phi)-g(\beta;\phi) |
\leq  2L_\lambda\delta(\widehat\phi,\phi),
\end{align*}
where $(\clubsuit)$ follows from the definition of $\widehat\beta$, and the last step follows from Lemma~\ref{lem:lipschitz_fid}. For the offline method, Lemma~\ref{lem:moment_error} and finite $|\mathcal U|$ give
	$\mathbb E[\delta(\widehat\phi^{\mathrm{off}},\phi)]
	=\mathcal O(N_{\mathrm{off}}^{-1/2})$.
	For the online method, the adaptive-count bound in the same lemma gives
	$\mathbb E[\delta(\widehat\phi^{(r)},\phi)]
	=\mathcal O(r^{-1/2})$.
	Substitution proves \eqref{eq:offline_conditional_gap}--\eqref{eq:online_conditional_gap}. 
\end{IEEEproof}

Theorem~\ref{thm:online_sample_convergence} evaluates both methods on the same empirical target while bounding the FD objective for the selected mixture. The following subsection compares their computational complexities.


\subsection{Computational Complexity Analysis}
\label{subsec:complexity_analysis}

Let $R\approx\lceil(M-|\mathcal U|B_0)/B\rceil$ be the number of online iterations, and let $C_{\mathrm{gen}}$ and $C_f$ be the costs of generating and featurizing one sample. Maintaining a full second moment costs $\mathcal O(m^2)$ per sampled feature and $\mathcal O(|\mathcal U|(m^2+m))$ storage across all units. For compactness, define $C_{\mathrm{samp}}\triangleq C_{\mathrm{gen}}+C_f+m^2$. We write $C_{\mathrm{solve}}$ for the cost of one FD minimization; in a dense implementation, each objective evaluation is typically dominated by the $m\times m$ matrix square root.

The total server-side complexity of Algorithm~\ref{alg:online_sampling_algo} is
\begin{align}
C_{\mathrm{online}} &=  MC_{\mathrm{samp}}+RC_{\mathrm{solve}}. \label{eq:online_total_complexity}
\end{align}
Algorithm~\ref{alg:offline_synthesis_algo} generates and featurizes $N_{\mathrm{off}}$ samples from every unit, solves once, reuses the selected pool samples, and generates additional samples only to fill per-unit shortfalls. Its leading complexity is
\begin{align}
C_{\mathrm{offline}} &=  |\mathcal U|N_{\mathrm{off}}C_{\mathrm{samp}}+C_{\mathrm{solve}} \notag\\
&\qquad +C_{\mathrm{gen}}\sum_{u\in\mathcal U}[\round{M\widehat\beta^{\mathrm{off}}_u}-N_{\mathrm{off}}]_{+} . \label{eq:offline_total_complexity}
\end{align}
Both methods store the final $M$ training samples. The offline method additionally constructs a uniform $|\mathcal U|N_{\mathrm{off}}$-sample pool before optimization, while the online method instead pays for $R-1$ additional FD solves. Consequently, online sampling has lower leading server complexity whenever
\begin{align*}
&|\mathcal U|N_{\mathrm{off}}C_{\mathrm{samp}}+C_{\mathrm{gen}}\sum_{u\in\mathcal U}[\round{M\widehat\beta^\mathrm{off}_{u}}-N_{\mathrm{off}}]_+\\
&\qquad\gtrsim MC_{\mathrm{samp}}+(R-1)C_{\mathrm{solve}}.
\end{align*}
This condition commonly favors the online method when generation and feature extraction are expensive, the unit bank is large, or its membership changes over time. The offline method is attractive when one FD solve is preferred and the uniformly sampled pools can be reused across several downstream tasks or optimization settings.

\begin{table*}[t]
	\centering
	\caption{Comparison of the offline and online methods. Rates use the same empirical real-data target; comparison with the population target adds the common $\mathcal O(|\mathcal S|^{-1/2})$ term.}
	\label{tab:offline_online_comparison}
	\resizebox{0.96\textwidth}{!}{%
		\begin{tabular}{lll}
			\toprule
			Aspect & Offline & Online \\
			\midrule
			Setup & Uniform per-unit pool; choose $N_{\mathrm{off}}$ & Plug-and-play through \textbf{drawSamples}; no preliminary pool \\
			Sampling pattern & Estimate every unit, solve once, then select and supplement & Estimate, allocate, and generate in one loop \\
			FD-objective gap & $\mathcal O(N_{\mathrm{off}}^{-1/2})$ & $\mathcal O(r^{-1/2})$ for the current decision \\
			FD solves & 1 & $R\approx M/B$ \\
			Server generation & $|\mathcal U|N_{\mathrm{off}}+\sum_{u\in\mathcal U}[\round{M\widehat\beta^\mathrm{off}_{u}}-N_{\mathrm{off}}]_+$; selected pool samples are reused & $M$; all samples enter the training pool \\
			Practical role & Single-solve method; reusable per-unit pools & Default for expensive generators or changing unit banks \\
			Main tradeoff & Some uniformly sampled items may remain unused & Repeated FD solves and forced exploration \\
			\bottomrule
	\end{tabular}}
\end{table*}

\section{Numerical Results}
\label{sec:simulation}

In this section, we first study the relationship between test
loss and FD on FashionMNIST \cite{Xiao2017}, then compare the proposed
method with proportional mixing, and assess learning performance
across datasets under data heterogeneity. 

\textbf{Common setup.}
Unless otherwise stated, the proposed method uses UNet2D-based latent diffusion models ($\approx$64\,M parameters), trained independently by each client. A frozen\footnote{The AutoencoderKL is a fixed, publicly available checkpoint shared by all parties and is therefore not part of the per-round communication payload.} AutoencoderKL (from DiT-XL/2) maps $128{\times}128$ RGB images to $4{\times}16{\times}16$ latent codes. Unless stated otherwise, we use the DPM++~\cite{DPM2} sampler with 100 sampling steps and InceptionV3~\cite{inceptionv3} as the FD backbone, in which case the FD reduces to the standard FID. Final classifiers are ResNet-18 models trained from scratch on the synthetic data by the server.

\begin{figure}[t]
	\centering
	\includegraphics[width=\columnwidth]{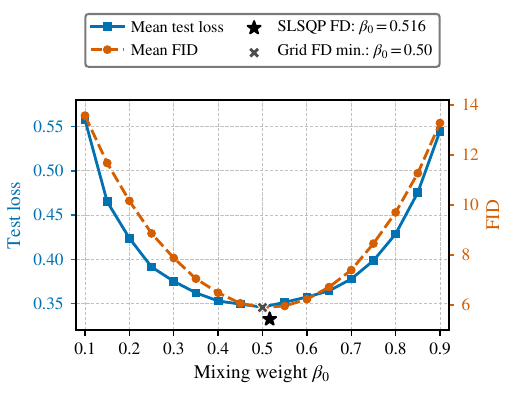}
	\caption{FashionMNIST class-0/6 sanity check. Blue solid squares show mean test loss (left axis), and orange dashed circles show mean FID (right axis) on the $\beta_0$ grid. The black star is the SLSQP optimizer, $\beta_{\mathrm{SLSQP}}=0.516$; the gray cross is the exhaustive grid-search minimum.}
	\label{fig:sanity_check}
\end{figure}

\subsection{Sanity Check: Two-Class FashionMNIST}
\label{subsec:sanity_check}

We begin by testing whether FD minimization identifies a mixing proportion close to the downstream-performance optimum. The experiment uses $K{=}2$ clients and binary classification on FashionMNIST classes 0 and 6. Each client has 6,000 training samples, with complementary class proportions: client~0 has 95\% class~0 and 5\% class~6, while client~1 has the reverse split. Each local generator is trained for 400 epochs; sampling uses DPM++ with 50 steps. We evaluate $\beta_0\in\{0,0.05,\ldots,1\}$, where $\beta_0$ is the proportion drawn from client~0, train a classifier at every grid point.

Fig.~\ref{fig:sanity_check} compares the continuous FD optimizer, the grid-search FD minimum, and downstream performance. SLSQP gives a mean optimizer of $\beta_{\mathrm{SLSQP}}=0.5161$ with mean FID $5.4398$, while exhaustive evaluation over the displayed grid gives its minimum mean FID, $5.9068$, at $\beta_{\mathrm{grid}}=0.50$. The mean downstream test loss is also minimized at $\beta_0=0.50$, where mean accuracy reaches $85.91\%$. Thus, the FD-selected and downstream-selected grid points agree, and the observed convex profile is consistent with Proposition~\ref{prop:offline_fd_convexity}.

\subsection{Comparison with Proportional Mixing}
\label{subsec:proportional_comparison}

We compare proportional and FD-guided mixing using two clients with equal, class-stratified training subsets and larger and smaller diffusion generators of approximately 3.94\,M and 0.99\,M parameters. FD-guided mixing optimizes a single client weight shared across classes. Both the FD-guided method and the proportional baseline use the same class proportions, synthetic-data budget (50,000 images), and downstream training. Table~\ref{tab:proportional_accuracy} shows lower loss and higher accuracy with FD-guided mixing on both datasets. These results support accounting for quality beyond local sample quantities.


\begin{table}[t]
    \centering
    \caption{Test loss and accuracy with proportional and FD-guided
    mixing. The classifier is ResNet-18.}
    \label{tab:proportional_accuracy}

    \small
    \setlength{\tabcolsep}{4pt}
    \renewcommand{\arraystretch}{1.12}

    \begin{tabular*}{\columnwidth}{@{\extracolsep{\fill}}llcc@{}}
        \toprule
        Metric & Dataset & Proportional & FD-guided \\
        \midrule
        \multirow{2}{*}{Loss $\downarrow$}
            & CIFAR-10 & 1.244  & \textbf{1.166}  \\
            & SVHN     & 0.6783 & \textbf{0.5719} \\
        \midrule
        \multirow{2}{*}{Accuracy (\%) $\uparrow$}
            & CIFAR-10 & 77.62 & \textbf{81.27} \\
            & SVHN     & 90.33 & \textbf{91.97} \\
        \bottomrule
    \end{tabular*}
\end{table}

\subsection{MedMNIST Non-IID Multi-Class Experiments}
\label{subsec:pathmnist_experiment}

We now turn to more challenging multi-class medical-image settings with highly non-IID partitions.

\subsubsection{Setup}
We use the $128{\times}128$ PathMNIST variant, which contains ${\approx}$90{,}000 training images. We partition it across $K{=}5$ clients using a Dirichlet distribution with concentration $\alpha{=}0.1$, producing highly skewed shards (e.g., client~0 receives 8{,}745 out of 10{,}301 samples from class~0; client~4 holds nearly all of class~5). This yields $|\mathcal{U}|{=}35$ generation units. Each client trains a class-conditional diffusion model for 200 epochs. The logged run shown in Fig.~\ref{fig:algo1_convergence} begins with a $|\mathcal{U}|\times B_0 = 35 \times 64 = 2,240$-sample warm start, uses nominal online batches of $B_r=B=256$ samples, and truncates the final batch to attain exactly $M{=}44{,}998$ synthetic images after 168 online iterations. 
For comparison, we report FedAvg with $T{=}200$ communication rounds as a multi-round reference, 
and compare against three OFL baselines run on the same partition: \textsc{IntactOFL}~\cite{IntactOFL}, \textsc{DENSE}~\cite{DENSE}, and FedCVAE~\cite{FedCVAE}. 
FedCVAE uses the same data partition and synthetic-data budget.

On TissueMNIST, we use the same partitioning protocol, generator architecture, and server-side synthesis pipeline. We choose the stronger \textsc{IntactOFL} as a baseline, so the cross-dataset studies below compare these two methods. 


\subsubsection{Main Results}

Table~\ref{tab:main_results} summarizes the main $K{=}5$, $\alpha{=}0.1$ comparison on PathMNIST, where all reference baselines are available. Our method achieves $90.57\%$ mean test accuracy, higher than the $T{=}200$-round FedAvg reference ($88.66\%$) while requiring only one client-to-server upload, and improves over the one-shot baselines \textsc{IntactOFL} ($74.46\%$ mean) and \textsc{DENSE} ($38.48\%$) in this setting. FedCVAE reaches $42.88\%$ test accuracy.

\begin{table}[t]
	\centering
	\caption{Main PathMNIST test accuracy (\%) at $K{=}5$, $\alpha{=}0.1$. For \textsc{IntactOFL} and the proposed method, values are mean $\pm$ standard deviation over completed random-seed runs.}
	\label{tab:main_results}
	\resizebox{\columnwidth}{!}{%
		\begin{tabular}{lcc}
			\toprule
			Method & Communication rounds & Test accuracy \\
			\midrule
			Centralized Learning & --- & \textit{94.36} \\
			FedAvg~\cite{fedavg17} & $T{=}200$ & \textit{88.66} \\
			\textsc{IntactOFL}~\cite{IntactOFL} & 1 & 74.46 $\pm$ 10.40 \\
			\textsc{DENSE}~\cite{DENSE} & 1 & 38.48 \\
			{FedCVAE~\cite{FedCVAE}} & 1 & {42.88} \\
			\textbf{Ours}  & 1 & \textbf{90.57 $\pm$ 1.05} \\
			\bottomrule
		\end{tabular}%
	}
\end{table}

\subsubsection{Convergence of the Online Sampling Process}

\begin{figure}[t]
	\centering
	\includegraphics[width=\columnwidth]{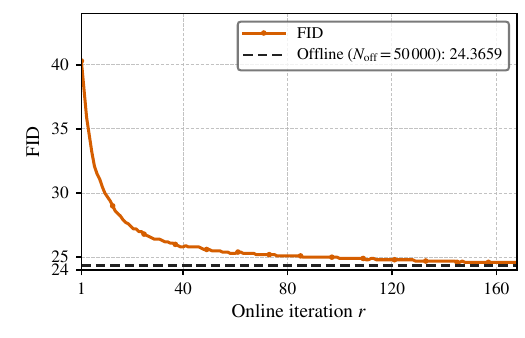}
	\caption{Logged FID for the PathMNIST $K{=}5$, $\alpha{=}0.1$ run over $r=1,\ldots,168$. Orange denotes FID. The black dashed horizontal line marks the offline resultant $\mathrm{FID}_{\mathrm{off}}=24.3659$ at $N_{\mathrm{off}}=50{,}000$.}
	\label{fig:algo1_convergence}
\end{figure}

Fig.~\ref{fig:algo1_convergence} reports the estimated FD values recorded by Algorithm~\ref{alg:online_sampling_algo}. They decrease from $40.3$ at $r{=}1$ to $24.6$ at $r{=}168$. The black dashed horizontal line records the offline benchmark $\mathrm{FID}_{\mathrm{off}}=24.3659$ obtained with $N_{\mathrm{off}}=50{,}000$. The estimated FD decreases over the online iterations, reaching a final value close to the offline reference.


\subsection{Communication Overhead Analysis}
\label{subsec:comm_overhead}

Table~\ref{tab:comm_overhead} quantifies the aggregate communication for the $K{=}5$ PathMNIST setting described above and reports the corresponding test accuracy from Table~\ref{tab:main_results}. FedAvg exchanges a ResNet-18 (11.7M parameters, approximately $47\,\mathrm{MB}$ at float32) with every client in each of $T{=}200$ rounds, giving approximately $KT(47\,\mathrm{MB})=47\,\mathrm{GB}$ in each direction. In our framework, client $k$ uploads its measured UNet2D-based LDM checkpoint (approximately $245\,\mathrm{MB}$), its sample count $|\mathcal S_k|$, and the empirical InceptionV3 feature statistics $(\widehat\mu_{\mathbf D_k},\widehat\Sigma_{\mathbf D_k})$. With $m{=}2048$, transmitting the mean and the symmetric covariance in float32 requires
$2048{\times}4+(\tfrac{2048\times (2048+1)}{2} )\times 4 \approx8.4\,\mathrm{MB}$ per client. The final deployed model is one ResNet-18, whereas \textsc{IntactOFL} broadcasts a $K$-model ensemble.

\begin{table}[t]
	\centering
	\caption{Aggregate communication over all $K{=}5$ clients (PathMNIST, float32 weights). FedAvg uses $T{=}200$ rounds.}
	\label{tab:comm_overhead}
	\resizebox{\columnwidth}{!}{%
		\begin{tabular}{lcrrr}
			\toprule
			Method & Rounds & Upload $\uparrow$ & Download $\downarrow$ & Acc.\ (\%) \\
			\midrule
			FedAvg~\cite{fedavg17}               & 200 & $\approx47$\,GB & $\approx47$\,GB & 88.66 \\
			\textsc{IntactOFL}~\cite{IntactOFL} &   1 & 235\,MB & 1.2\,GB & 74.46 \\
			\textsc{DENSE}~\cite{DENSE}         &   1 & 235\,MB & 235\,MB & 38.48 \\
			\midrule
			\textbf{Ours}                        & \textbf{1} & 1.24\,GB & 235\,MB & \textbf{90.57} \\
			\bottomrule
	\end{tabular}}
\end{table}

Communication is concentrated in one client-to-server upload, after which clients may disconnect while the server performs synthesis and training. The measured generator-based payload is $(245+8.4)\mathrm{MB}\times5 \approx 1.24\,\mathrm{GB}$ across five clients: substantially smaller than the $47\,\mathrm{GB}$ client-to-server traffic of the 200-round FedAvg reference. 
Lossless compression of the generators and models can further
reduce this one-time communication cost.

\begin{figure*}[t]
	\centering
	\begin{minipage}{0.49\textwidth}
		\centering
		\includegraphics[width=0.93\linewidth]{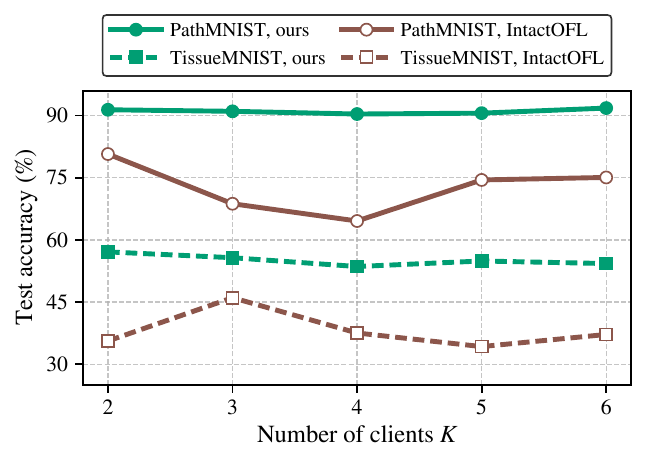}
	\end{minipage}\hfill
	\begin{minipage}{0.49\textwidth}
		\centering
		\includegraphics[width=0.93\linewidth]{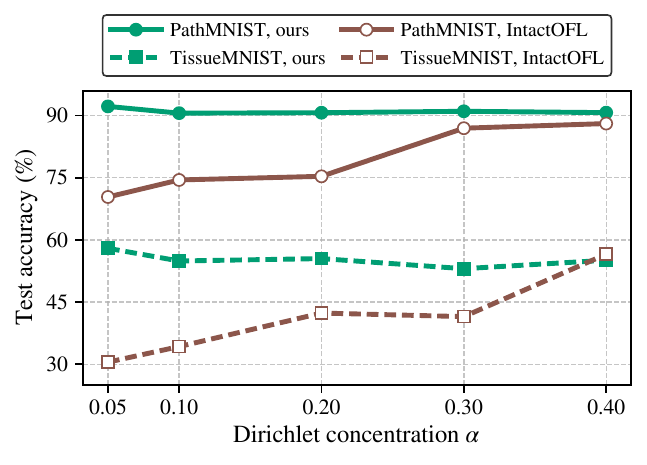}
	\end{minipage}
	\caption{Cross-dataset robustness on MedMNIST. Green filled markers denote the proposed method, and brown open markers denote \textsc{IntactOFL}; circles with solid lines denote PathMNIST, and squares with dashed lines denote TissueMNIST. Left: effect of the number of clients $K$ with $\alpha{=}0.1$ fixed. Right: effect of Dirichlet concentration $\alpha$ with $K{=}5$ fixed. 
    For each \textsc{IntactOFL} run, the reported accuracy is the better result of the static ensemble and the trained gating MoE.}
	\label{fig:medmnist_sweeps}
\end{figure*}

\subsection{Effect of the Number of Clients}
\label{subsec:sweep_k}



We repeat the MedMNIST experiments for $K\in\{2,3,4,5,6\}$,
fixing $\alpha=0.1$ and all other hyperparameters. Each $K$
uses an independent Dirichlet repartition, so $|\mathcal U|$,
per-client sample budgets, and per-unit generator quality vary
jointly. Fig.~\ref{fig:medmnist_sweeps}(left) and Table~\ref{tab:sweep_k} report the mean accuracies.

Across $K$, our PathMNIST accuracy ranges from $90.36\%$ to $91.79\%$,
versus $64.57$--$80.71\%$ for \textsc{IntactOFL}. TissueMNIST accuracy
is lower, but our method maintains $53.59$--$57.12\%$ and exceeds
\textsc{IntactOFL} by a substantial margin. These results
indicate greater robustness to changing client counts for
optimized synthetic-data mixtures than for ensembles of
heterogeneous local predictors.

\begin{table}[t]
	\centering
	\caption{Mean test accuracy (\%) as a function of the number of clients $K$, with $\alpha{=}0.1$ fixed.}
	\label{tab:sweep_k}
	\resizebox{\columnwidth}{!}{%
		\begin{tabular}{llccccc}
			\toprule
			Dataset & Method & $K{=}2$ & $K{=}3$ & $K{=}4$ & $K{=}5$ & $K{=}6$ \\
			\midrule
			PathMNIST & \textbf{Ours} & \textbf{91.38} & \textbf{91.01} & \textbf{90.36} & \textbf{90.57} & \textbf{91.79} \\
			PathMNIST & \textsc{IntactOFL}~\cite{IntactOFL} & 80.71 & 68.73 & 64.57 & 74.46 & 75.07 \\
			TissueMNIST & \textbf{Ours} & \textbf{57.12} & \textbf{55.72} & \textbf{53.59} & \textbf{54.93} & \textbf{54.31} \\
			TissueMNIST & \textsc{IntactOFL}~\cite{IntactOFL} & 35.64 & 46.07 & 37.57 & 34.29 & 37.21 \\
			\bottomrule
	\end{tabular}}
\end{table}

\subsection{Effect of Data Heterogeneity}
\label{subsec:sweep_alpha}



With $K=5$ fixed, we vary the Dirichlet concentration
$\alpha\in\{0.05,0.1,0.2,0.3,0.4\}$; smaller $\alpha$ increases
label skew. Fig.~\ref{fig:medmnist_sweeps}(right) and Table~\ref{tab:sweep_alpha} show the results.

Our PathMNIST accuracy remains above $90\%$ at all tested $\alpha$, exceeding \textsc{IntactOFL}, which improves as heterogeneity decreases. On TissueMNIST,
our gains are $11.56$--$27.45$ percentage points for
$\alpha\le0.3$. At $\alpha=0.4$, \textsc{IntactOFL} achieves
$56.56\%$, above our $55.11\%$. This is
consistent with greater ensemble stability on balanced local
data; our method may be particularly useful under strong
heterogeneity. 

\begin{table}[t]
	\centering
	\caption{Mean test accuracy (\%) as a function of the Dirichlet concentration $\alpha$, with $K{=}5$ fixed.}
	\label{tab:sweep_alpha}
	\resizebox{\columnwidth}{!}{%
		\begin{tabular}{llccccc}
			\toprule
			Dataset & Method & $\alpha{=}0.05$ & $\alpha{=}0.1$ & $\alpha{=}0.2$ & $\alpha{=}0.3$ & $\alpha{=}0.4$ \\
			\midrule
			PathMNIST & \textbf{Ours} & \textbf{92.19} & \textbf{90.57} & \textbf{90.67} & \textbf{91.02} & \textbf{90.69} \\
			PathMNIST & \textsc{IntactOFL}~\cite{IntactOFL} & 70.36 & 74.46 & 75.34 & 86.94 & 88.06 \\
			TissueMNIST & \textbf{Ours} & \textbf{57.99} & \textbf{54.93} & \textbf{55.50} & \textbf{53.07} & 55.11 \\
			TissueMNIST & \textsc{IntactOFL}~\cite{IntactOFL} & 30.54 & 34.29 & 42.37 & 41.51 & \textbf{56.56} \\
			\bottomrule
	\end{tabular}}
\end{table}

\section{Conclusion}
\label{sec:conclusions}
In this paper, we studied one-shot CL through local generative modeling and server-side selective synthesis. We proposed a unified framework in which each client uploads a parametric representation of its local data distribution in the form of a synthetic data generator to the server, enabling the server to construct a synthetic training set and train a downstream learning model without further client interaction. The Wasserstein risk-transfer bound shows that the generalization performance of downstream learning is bounded by the Wasserstein-2 distance between the synthetic and real data distributions. We then 
formulated a tractable surrogate for distribution matching using the FD between the corresponding feature-domain distributions, characterized by their feature-domain means and covariances. This result demonstrates the importance of data-quality-aware synthetic data mixing and provides a tractable objective for this purpose. Then, we proposed an offline data-mixing optimization algorithm that uses estimated data statistics to minimize the FD between the real and synthetic distributions. To reduce the computational complexity, we further introduced an online alternative that jointly refines the statistics estimates and synthesizes new samples. Experiments on real-world datasets demonstrate that the proposed CL approach improves upon existing distributed learning methods in terms of both learning accuracy and communication efficiency, particularly under strong data heterogeneity.

\bibliographystyle{IEEEtran}
\bibliography{IEEEabrv, journal}

\end{document}